\documentclass{IEEEoj}
\usepackage{cite}
\usepackage{graphicx,color}
\usepackage{subcaption}
\usepackage[noend]{algpseudocode}
\usepackage{algorithm}
\usepackage{amsmath,amssymb,amsfonts}
\usepackage{textcomp}
\usepackage{gensymb}
\usepackage{xcolor}
\usepackage{soul}
\usepackage{mathtools}
\let\labelindent\relax
\usepackage{enumitem}
\def\BibTeX{{\rm B\kern-.05em{\sc i\kern-.025em b}\kern-.08em
    T\kern-.1667em\lower.7ex\hbox{E}\kern-.125emX}}
\AtBeginDocument{\definecolor{ojcolor}{cmyk}{0.93,0.59,0.15,0.02}}
\def\OJlogo{\vspace{-14pt}\includegraphics[height=28pt]{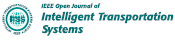}}

\begin{document}
\receiveddate{30 June 2025}
\reviseddate{26 September 2025, 3 November 2025, and 22 January 2026}
\accepteddate{28 February 2026}
\publisheddate{4 March 2026}
\doiinfo{10.1109/OJITS.2026.3670457}

\title{LOGIC+: LiDAR-Only Geometric-Intensity Confidence Grids for Drivable Area Estimation}

\author{JUAN LUIS HORTELANO\authorrefmark{1}, VÍCTOR JIMÉNEZ-BERMEJO\authorrefmark{1}, AND JORGE VILLAGRA.\authorrefmark{1}}
\affil{The authors are with Universidad Politécnica de Madrid - CSIC, Centre for Automation and Robotics(CAR), ctra. de Campo Real Km 0.200, 28500 Arganda del Rey, Madrid, Spain.}

\corresp{CORRESPONDING AUTHOR: Juan Luis Hortelano (e-mail: juanluis.hortelano@csic.es).}
\authornote{This work has been funded by MCIN/AEI/10.13039/501100011033 with the projects TRUEMAP (PID2024-162517OB-I00) and HAL4SDV (PCI2024-153481), and by the European Commission and KDT Joint Undertaking through the Project HAL4SDV (101139789).}
\markboth{Preparation of Papers for IEEE OPEN JOURNALS}{Author \textit{et al.}}

\begin{abstract} 
Autonomous vehicles today rely on high-definition maps for navigation and scene understanding. The creation and maintenance of these maps are costly processes that raise the entry bar for the deployment of autonomous driving technologies in the real world. A potential solution to this problem is estimating the drivable area in real time, a capability made possible by recent advancements in sensor technology and particularly relevant for complex urban environments. LiDAR-only methods for detecting drivable area are scarce and typically appear in fusion frameworks with other sensor technologies. Nevertheless, the optimization of single-sensor modalities coupled with flexible fusion solutions are key to unlock the dependencies on high-definition maps that navigation systems have nowadays. In this work we propose LOGIC+: a LiDAR-Only Geometric-Intensity Confidence Grids drivable area estimation algorithm. The approach leverages both local and non-local geometric features of point clouds, using non-parametric techniques for intensity analysis. These features are treated as individual drivability estimations and computed with confidence maps that allow for intelligent fusion in a Linear-Opinion Pool. The fused drivability proposals are combined with occupancy information and input into a Dynamic Occupancy Grid to handle moving obstacles in the environment. The proposed method is tested in the Waymo Open Dataset which includes diverse urban driving scenes where is able to match the performance of state-of-the-art approaches without training or case-by-case parameter tuning. 
\end{abstract}


\maketitle

\section{Introduction}
\IEEEPARstart{D}{rivable} area understanding lies at the core of autonomous driving systems in urban environments, with many approaches relying on high-definition maps to achieve state-of-the-art performance~\cite{medina2023ia,trentin2023multi,jimenez2023object}. The creation and maintenance of these maps is costly as the precision needs to be sufficiently high and the environment changes daily. One way of tackling this issue is for autonomous vehicles to develop the skill of estimating drivable area online while distinguishing different types of traversable areas.

Most works in the literature address online drivable area estimation by using camera sensors and neural networks. While this strategy yields good results, it is also subject to different issues that affect camera sensors, such as illuminations changes, shadows, texture variability and the availability of large datasets for training~\cite{hortelano2023recent}. In contrast, this work seeks to obtain reliable drivable area estimations by only using LiDAR sensors with a non-learning-based approach. LiDARs have significant advantages, such as independence from lighting conditions or a higher precision in measuring environment 3D information. Non-learning-based techniques do not depend on high quantities of labelled data, can generalize better to unseen scenarios and their behaviour is more easily traceable. 

In addition to estimating drivable area, safe navigation for autonomous vehicles requires information about obstacles and free space in the environment. To address this need, this work proposes extending the estimation of drivable area with occupancy information, producing a more complete environment representation. Therefore, the proposed approach is two-fold: (i)~the estimation of the drivable area from LiDAR information by using non-learning-based techniques and (ii)~the incorporation of occupancy information in addition to time-filtering.

The first part is founded on previous work~\cite{logic} that shows that the drivable area can be modeled using only LiDAR data without relying on learning-based techniques. In this work new techniques to compute drivable area are presented and the fusion between them is improved. The first step consists in performing a coarse ground segmentation and then generating four different types of drivability estimations from the LiDAR point cloud: channel-based, layer-based, angular and intensity. These drivability estimations are based on local geometric features in the case of channels and layers, non-local geometric features in the case of angular drivability and non-geometric features in the case of the intensity drivability. Each computed drivability estimation is modeled as probability of drivability and a confidence map is computed for them. These confidence maps model the trust of each generated drivability estimation depending on different factors: distance to the sensor, measurement density, deviation from the mean, logic-geometric relation between points, etc. They are fused using Linear Opinion Pool, which incorporates the computed confidence by generating a general drivability grid through a weighted sum of each individual drivability grid. 

The second part consists in integrating the fused drivability grid into a Dynamic Occupancy Grid (DOG) framework obtaining a Drivable Dynamic Occupancy Grid (DDOG). To achieve this, the occupancy is computed from LiDAR scans and then it is combined with the drivability estimation using Dempster-Shafer Theory (DST)~\cite{dempster1968generalization,shafer1976mathematical} to produce an environment representation in terms of Occupied, Free-Drivable, Free-Non-Drivable and Unknown. Finally, to improve the estimation, this environment representation is introduced into a time-filtering stage using a DOG approach that allows handling dynamic obstacles.

The main contributions of this paper are:
\begin{itemize}[noitemsep,topsep=2pt]
    \item A method for drivable area estimation in urban environments that relies solely on LiDAR information and does not depend on learning techniques.
    \item New methods for exploiting the LiDAR point cloud to generate features that cover a wide range of techniques: local geometric, non-local geometric and non-geometric.
    \item The use of a fusion stage that allows for the inclusion of estimation confidence for each of the proposed techniques and any future techniques that may be developed.
    \item The integration into a framework that is able to represent occupancy information and deal with dynamic obstacles. 
\end{itemize}

\begin{figure}[htbp]
\centerline{\includegraphics[width=0.8\linewidth]{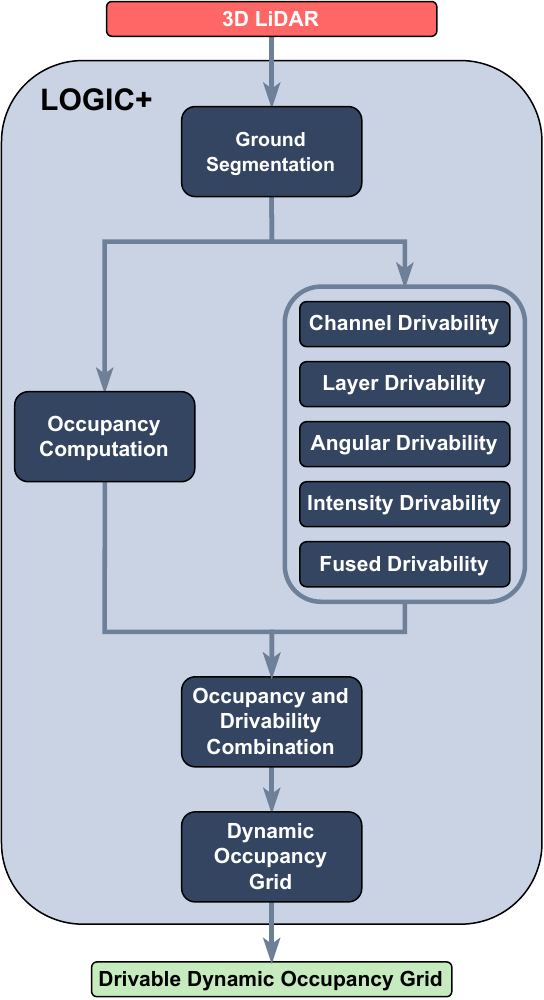}}
\caption{Diagram of the LOGIC+ algorithm. Follows the taxonomy proposed in~\cite{hortelano2023recent}.}
\label{fig:algorithm}
\end{figure}

The main assumption that the framework makes is that the vehicle is always on the road and therefore this methodology is not applicable to off-road scenarios. Figure \ref{fig:algorithm} shows a schematic of the proposed framework, where each box represents a stage of the algorithm that will be described below.

The rest of the paper is structured as follows. Section~\ref{sec:related_work} presents the state-of-the-art relative to the proposed work. Section \ref{sec:ground_segmentation} details the initial stage of the algorithm that processes the raw point cloud to perform a coarse ground segmentation.
Section~\ref{sec:observation_generation} describes the generation of each of the four proposed drivability estimations. Section~\ref{sec:DDOG} describes the environment representation using a DDOG with subsections detailing the modelling of the hypotheses as masses using the Dempster-Shafer Theory, the occupancy computation, the fusion of the drivability estimations with occupancy and the filtering of the generated drivability grid over time. Section~\ref{sec:experiments} studies the performance of the algorithm and tries to contextualize within current works. Finally, Section~\ref{sec:conclusion} provides concluding remarks and discusses future works.

\section{Related Work}\label{sec:related_work}
This section describes state-of-the-art techniques to detect drivable area using RGB sensors, LiDAR only methods, commonly used fusion technologies, and various approaches to world modeling.

Drivable area estimation has seen an influx of new development, aided by the publication of perception datasets that offer a diverse set of sensors and rich labelling, such as~\cite{kitti, waymodataset, nuscenes, wilson2023argoverse}. They all include public benchmarks where algorithms compete. In these benchmarks, RGB-based algorithms often top the performance charts. The main reason behind this is a symbiosis created by applying state-of-the-art image segmentation algorithms from the computer vision field to the drivable area estimation field. Some of the main players in this area are SNE-RoadSeg~\cite{fan2020sne}, YOLOP~\cite{wu2022yolop}, BGS-YOLO~\cite{liu2024enhancing} or HybridNets~\cite{vu2022hybridnets}. A novel work that focuses on segmenting road markings using neural networks is presented in~\cite{lee2021semi}.

RGB-based drivable area estimation algorithms dominance in public benchmarks creates an opportunity for LiDAR-based algorithms to try to match their performance. LiDAR sensors show some advantages over RGB sensors such as higher precision, direct 3D information and non-dependency on light conditions. An algorithm that borrows classical RGB segmentation techniques, such as Convolutional Neural Networks, but applies them to LiDAR point clouds is Rangenet++~\cite{rangenet++}. This strategy uses an encoder–decoder hourglass-shaped architecture on a range image produced by LiDAR point cloud projecting. Other algorithms try to learn directly on raw unordered point clouds. The main example of this is PointNet~\cite{qi2017pointnet}, which uses max-pooling to combine features and generate permutation-invariant feature extractors. 

In addition to learning-based methods, LiDAR-based drivable area estimation development also sees significant activity from non-learning-based methods. These algorithms try to fit geometrical models or probabilistic frameworks to detected features on the point cloud. They prioritize a more generalizable approach against slightly lower performance on the benchmarks when compared to learning-based methods. A common approach for LiDAR-only drivable area estimation is to assume an ordered point cloud and search for features by channel or by layer. The work presented in~\cite{ali2021drivable,yu2024lidar} studies layers to detect anomalies on the ground and produce drivable area estimations. 
The authors in ~\cite{shan2018bayesian} produce a dense height grid from sparse height data and then they derive drivable area estimations by thresholding angle differences. The work presented in~\cite{xue2023traversability} expands the previous one by applying a local convexity criterion and a region growing algorithm to generate traversability maps. The geometric features generated by these methods are subtle, making it challenging for them to effectively differentiate between types of ground.

Another type of feature that is not geometrical but can be used to derive drivability information is the intensity values that are associated with the points in a LiDAR point cloud. The authors in~\cite{certad2022road} use dynamic thresholding techniques to identify road markings by their intensity differences. In~\cite{huang2021real}, the proposed method performs a coarse ground segmentation using RANSAC, then identifies features in high density point clusters and applies intensity thresholding to classify curb areas. These methods do not differentiate between ground labels, but nevertheless introduce interesting ideas around adaptive thresholding of intensity. 

To model the world based on drivability estimations, several works presented in this section use Binary Bayesian Filters (BBF)~\cite{logic,xue2023traversability,shan2018bayesian,sanchez2024transitional}. These grids model drivability as probability and perform a prediction loop that takes previous grids as input to produce filtered grids. While this approach is able to model the drivable surface, it does not address additional environment features, such as occupancy information, which is fundamental for safe navigation. Considering this, the works by~\cite{richter2020semantic,kurdej2015map} add new hypothesis to this estimation, including different types of obstacles and ground on top of occupancy information. However, they do not directly deal with the modelling of dynamic objects that usually degrades the performance of BBF approaches by inducing noisy tails behind them \cite{logic}.

Another issue to deal with is the handling of conflicting information when fusing several estimations in the same grid. To tackle this, some works use Dempster-Shafer Theory~\cite{kurdej2015map,steyer2018grid}, which uses masses instead of probability to handle a number of different conflicting hypotheses. Nevertheless, these methods by themselves still lack the ability to deal with a dynamic environment. 
  
To address the objectives of temporal filtering, occupancy and dynamics estimation, the chosen environment representation is a DDOG. DDOGs use classical occupancy estimation while extending the occupied space to include its dynamic state. 

\section{Ground Segmentation}\label{sec:ground_segmentation}

The initial stage of LOGIC+ is to segment the ground in the LiDAR point cloud so obstacle and ground points are found. Obstacle points will be used for modeling the occupied space in Section~\ref{sec:occupancy_computation}, while ground points will be further analyzed for estimating drivable and non-drivable area in Sections~\ref{sec:channel_observation}, \ref{sec:layer_observation} and \ref{sec:angular_observation}. 

\begin{figure}[htbp]
\centerline{\includegraphics[width=0.9\linewidth]{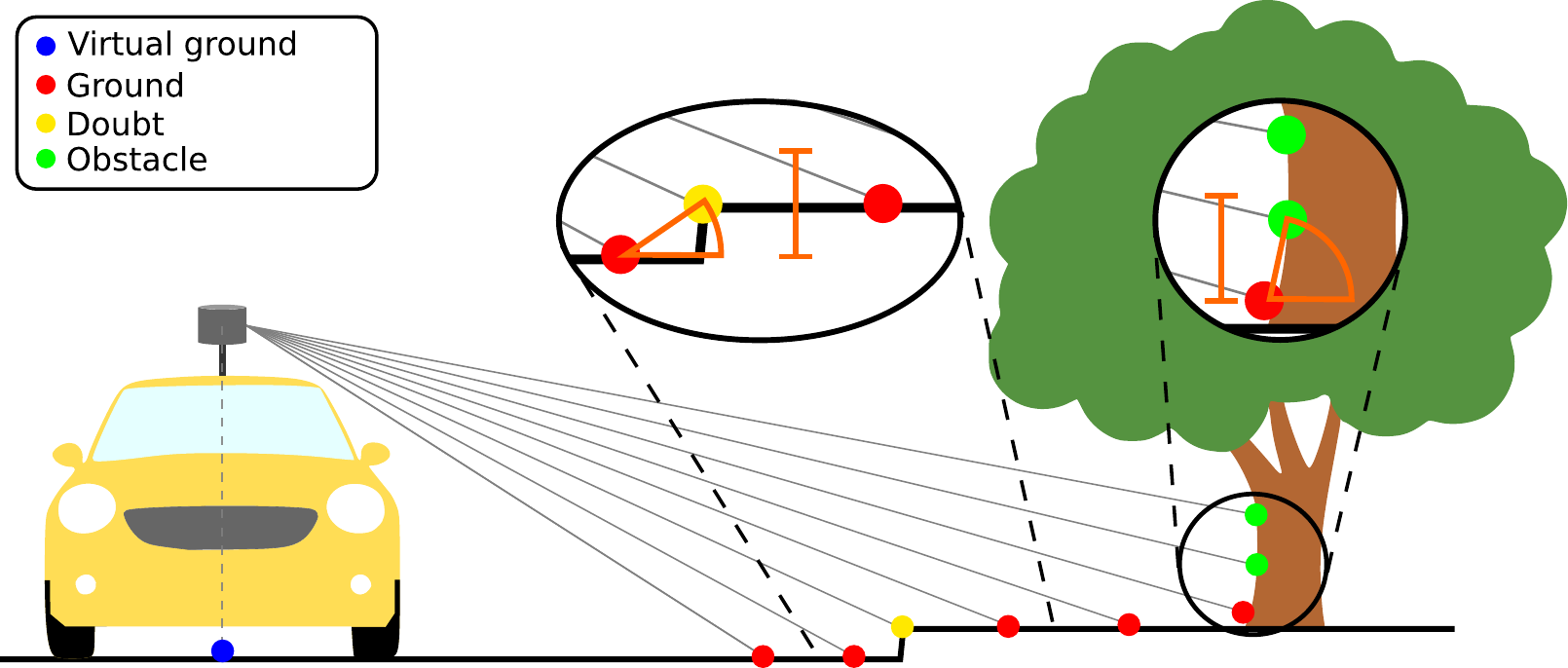}}
\caption{Channel-based ground segmentation algorithm.}
\label{fig:channel_based}
\end{figure}

The ground segmentation algorithm used follows the proposal made in~\cite{channel_based}, but is briefly explained here to support the subsequent stages of the algorithm. It works by dividing an ordered point cloud in channels and then performing geometric analysis on them. Channels are sets of points which share the same azimuth angle, ordered vertically from the lowest to the highest angled beam of  the LiDAR. Each point is assigned one of two labels: \textit{obstacle} and \textit{ground}. Figure~\ref{fig:channel_based} shows a diagram of a channel going through the segmentation process.

Initially, a virtual point under the vehicle is created that gets directly classified as \textit{ground}, then the subsequent radial points are checked for their adequacy to be labeled as \textit{obstacle} by applying two heuristics:
\begin{itemize}
    \item Slope: If the angle between subsequent points is greater than a threshold $s$ the studied point gets labeled as \textit{obstacle}.
    \item Closer gap: If the studied point is closer to the LiDAR than the previous one it gets marked as \textit{obstacle}.
\end{itemize}

Subsequently, the following check is done to confirm the point as \textit{obstacle} or label it as \textit{doubt}:

\begin{itemize}
    \item Height gradient: If the height gradient between a potential \textit{obstacle} and the last confirmed \textit{ground} point does not exceed a threshold $g$ it is labelled as \textit{doubt}.
\end{itemize}

Once an \textit{obstacle} label has been assigned, the algorithm starts searching for ground fitness again by checking for compliance with all of these three rules:

\begin{itemize}
    \item Further span: the point under study needs to be further off from the LiDAR than the last studied point.
    \item Smaller height: The studied point's height should be lower than the height of the last studied point.
    \item Ground height similarity: The studied point's height should be in the vicinity of the last confirmed \textit{ground} point's height.
\end{itemize}

\noindent If all of those criteria are met, the point is labeled again as \textit{ground}. Lastly, if the remaining \textit{doubt} points have not been confirmed as any other label they get marked as \textit{ground}.

\begin{figure}[htbp]
\centerline{\includegraphics[width=0.7\linewidth]{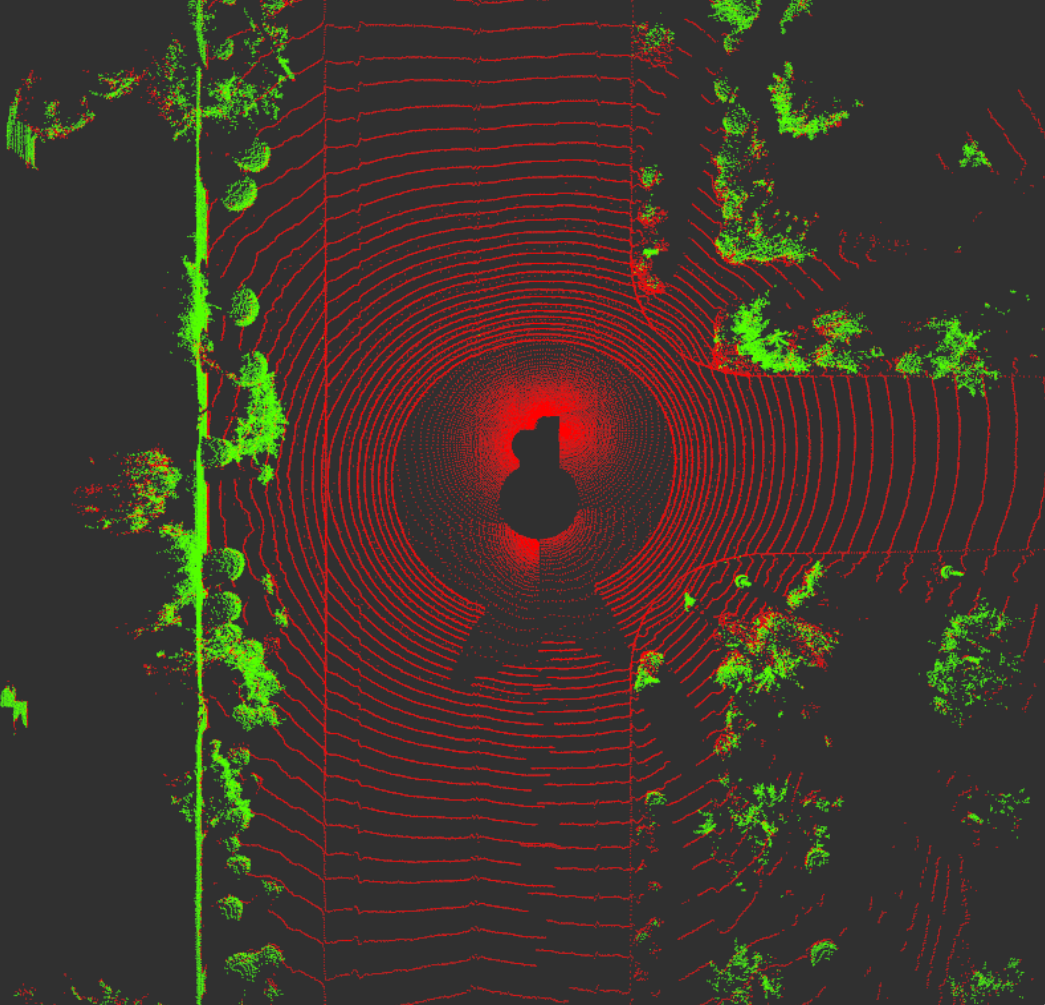}}
\caption{Ground Segmentation.}
\label{fig:ground_segmentation}
\end{figure}

This process is repeated for every channel in the point cloud to produce a fully segmented point cloud as the one seen in Figure \ref{fig:ground_segmentation}.

\section{Drivability Computation} \label{sec:observation_generation}

This section outlines the computation of drivable and non-drivable areas from LiDAR data, combining multiple techniques for a more complete and reliable drivability model. Four estimations are presented —Channel, Layer, Angular, and Intensity— each using probability and confidence grids. These grids are then fused at the grid level, weighted by their confidence values.

\subsection{Channel Drivability}\label{sec:channel_observation}

The concept behind this drivability estimation is to extend the segmentation in Section~\ref{sec:ground_segmentation} to exploit the geometric characteristics in the different types of ground. It creates three additional ground labels: \textit{road}, \textit{curb} and \textit{sidewalk}. 

To model the reliability of this extended labelling, the corresponding confidence values are computed for each point based on the relations between those labels and the assumptions made. Confidence is a value to measure trust in the estimated drivability. Its purpose is to reduce the complexity of drivable area estimation, thereby improving the subsequent fusion process. In this way, the impact of a non-reliable estimation is minimized by a low computed confidence. This idea is applied to improve the fusion strategy described in Section~\ref{sec:fused_driv}. 

The first step in the computation of channel drivability is to re-check all \textit{ground} points and apply a new set of rules:

\begin{itemize}
    \item Doubt to curb: If a point was labeled as \textit{doubt} in the basic channel-based segmentation, the point gets the \textit{curb} label. The reasoning behind this is based on the assumption that the vehicle is on the road and therefore a potential obstacle point that has not been confirmed by the height rule can be accepted as a \textit{curb}. 
    \item Flat surfaces: All points in a channel between a \textit{curb} and an \textit{obstacle} point are marked as \textit{sidewalk}. This rule builds on the previous one, which states that once a \textit{curb} point has been marked, the points behind it are non-drivable.
    \item Ground to road: The remaining \textit{ground} points are labeled as \textit{road}. Based on the first rule, all points between the ego-vehicle and a \textit{curb} or an \textit{obstacle} must be drivable.
\end{itemize}

\begin{figure}[htbp]
\centerline{\includegraphics[width=0.9\linewidth]{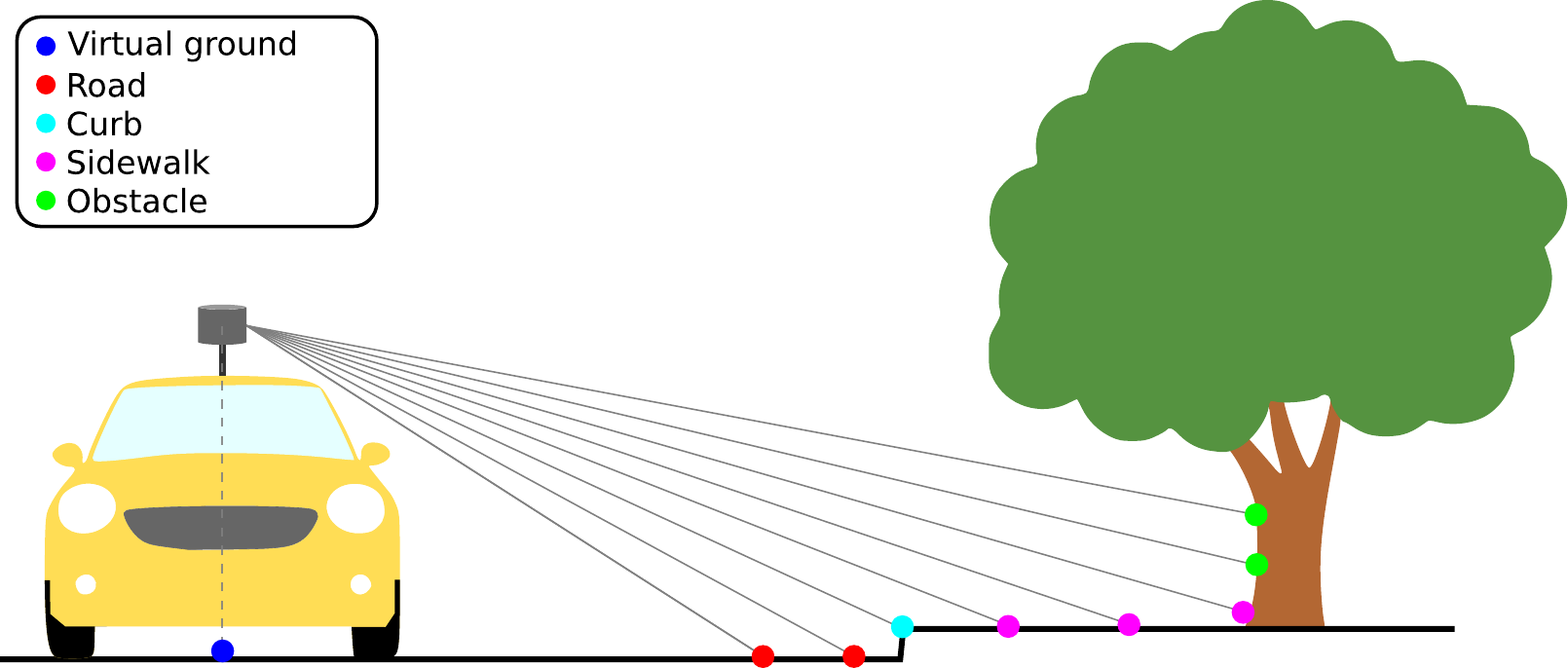}}
\caption{Extended Channel-based ground segmentation for \textit{road}, \textit{sidewalk} and \textit{curb}.}
\label{fig:extended_channel_based}
\end{figure}

The application of these rules can be seen in Figure \ref{fig:extended_channel_based}, where the cyan point is labeled as \textit{curb}, the purple points as \textit{sidewalk} and the remaining \textit{ground} point as \textit{road}.

\begin{figure}[!t]
\centering
\subfloat[Channel labels.]{\includegraphics[width=0.49\linewidth]{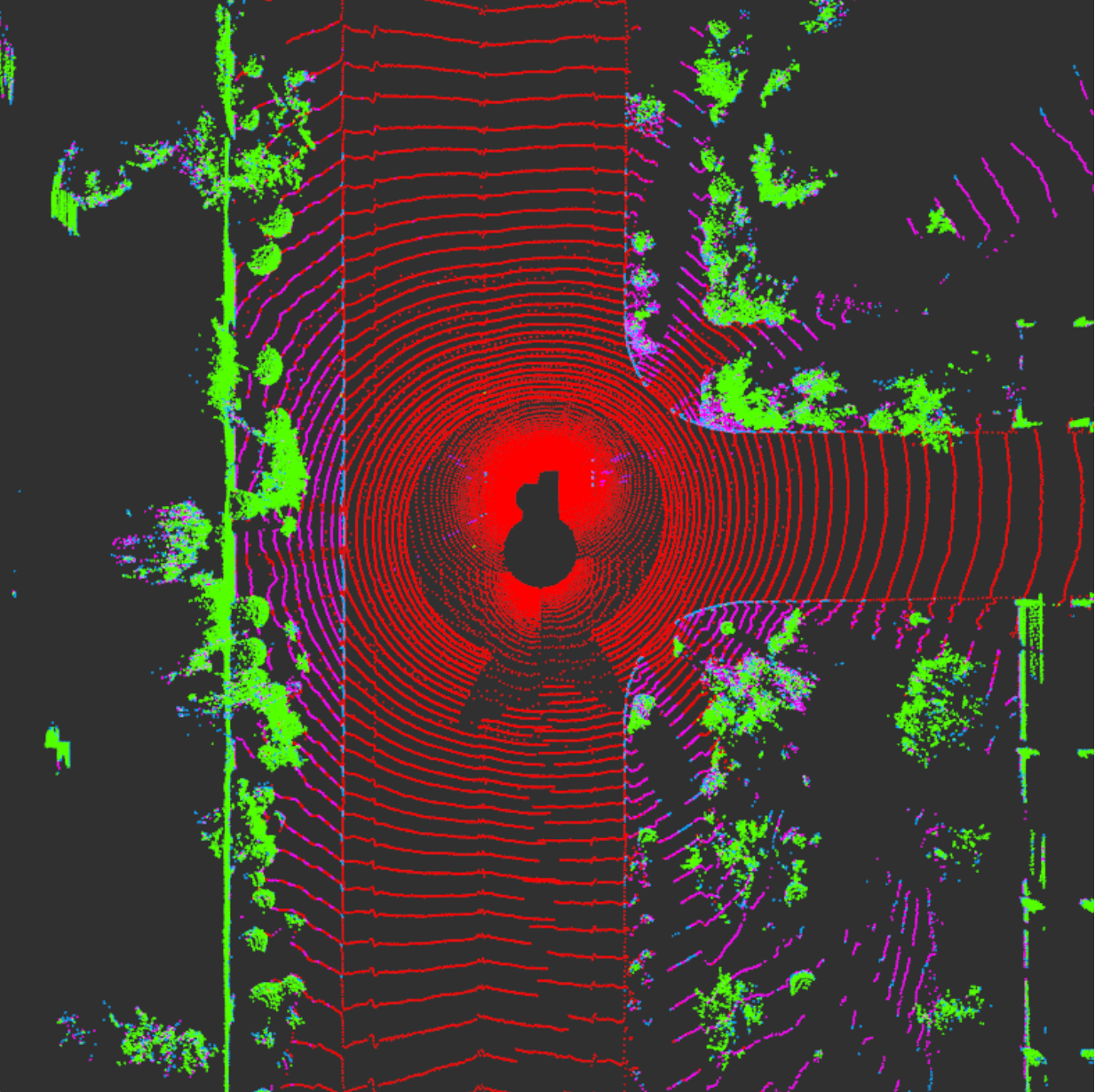}%
\label{fig:channel_pointcloud}} \hfill
\subfloat[Channel confidence.]{\includegraphics[width=0.49\linewidth]{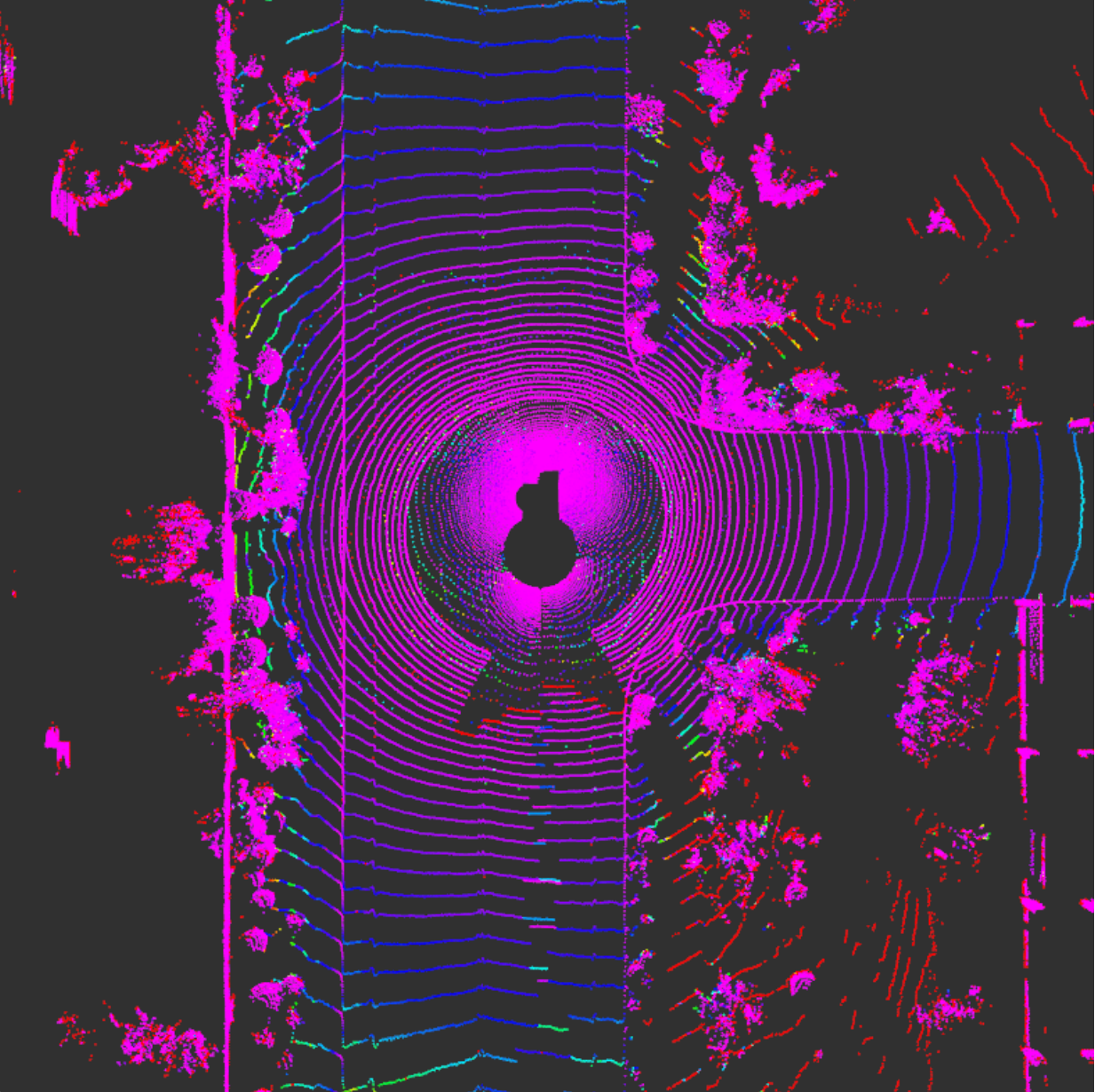}%
\label{fig:confidence_pointcloud}}
\caption{Channel segmented point cloud.}
\end{figure}

Applying this process results in a fully segmented point cloud, as shown in Figure~\ref{fig:channel_pointcloud}. 

Since this approach relies on manually chosen thresholds for the heuristics, it is sensitive to outliers in the form of misclassifications of bumps or dips as obstacles that could otherwise be drivable. Therefore, given the new point classification, a confidence value is computed for every point in the point cloud. First, the algorithm sets the confidence of every point to the maximum, which is one. Then the following set of rules are applied: 

\begin{itemize}
    \item Distance between consecutive points: one of the issues with the channel-based drivability is that local analysis becomes harder as the distance between layers grows. This is dealt with by reducing the channel confidence of the point using:
        \begin{equation*}
             C_{p}^{c} = min \left( 1, C_{p}^{c} \cdot \left(1 - \frac{d_{p,p_{1}}}{\epsilon}\right) \right)
        \end{equation*}
    where $C_{p}^{c}$ is the confidence of each point for the channel drivability, $d_{p,p_{1}}$ is the distance between consecutive points and $\epsilon$ is a parameter that models the distance considered reliable relative to the previous point.

    \item Sidewalk distrust: \textit{sidewalk} points reduce their confidence with a factor relative to their distance to the last \textit{curb} point following:
    \begin{equation*}
        C_{p}^{c} = min \left( 1, C_{p}^{c} \cdot \left(1 - \frac{d_{p,p_{c}}}{\gamma^{2}}\right) \right)
    \end{equation*}
    where $d_{p,p_{c}}$ is the distance between the studied point and the last \textit{curb} point and $\gamma$ is a parameter that models the expected reliable sidewalk length after a \textit{curb} point.
    
    \item Behind obstacles: even though there is three criteria to be met for a point to be classified as \textit{ground} behind an \textit{obstacle}, it is still a challenging task because obstacles generate occlusions and a potential loss of ground height reference. Therefore the point's confidence is reduced if it is behind an obstacle following:
    \begin{equation*}
        C_{p}^{c} = C_{p}^{c} \cdot \beta
    \end{equation*}
    where $\beta<1$, is a damping parameter.

\end{itemize}

The output of the application of this set of rules can be seen in Figure \ref{fig:confidence_pointcloud}, where each point's channel confidence is represented by color coding based on temperature; warmer colors such as red represent lower confidence values and colder colors such as magenta represent higher confidence values.

Once the labels and the confidences of the point cloud have been computed, they are then used as the basis to generate the Channel Drivability and Channel Confidence grids. 

\begin{figure}[!t]
\centering
\subfloat[Channel Drivability Grid.]{\includegraphics[width=0.49\linewidth]{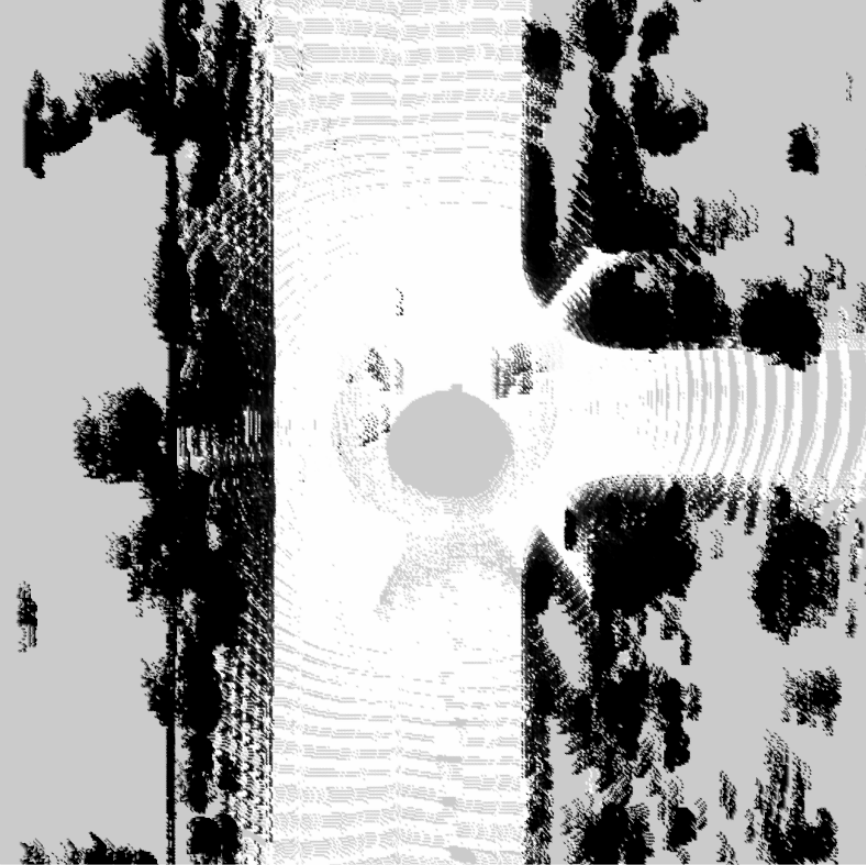}%
\label{fig:cb_drivability}} \hfill
\subfloat[Channel Confidence Grid.]{\includegraphics[width=0.49\linewidth]{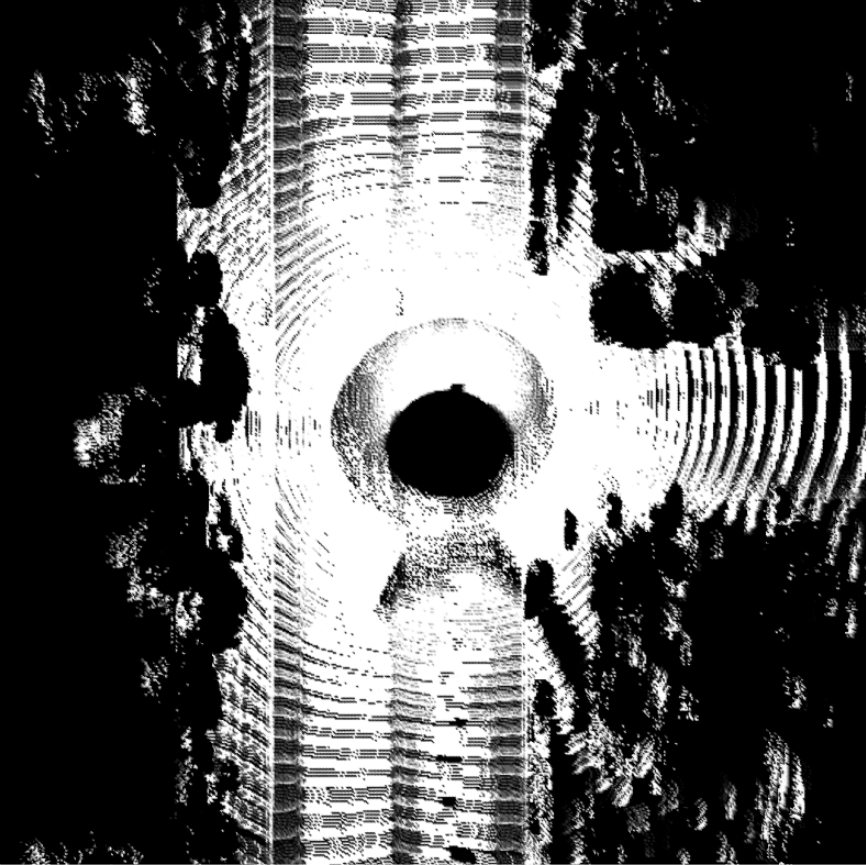}%
\label{fig:cb_confidence}}
\caption{Channel Drivability.}
\end{figure}

The Channel Drivability grid is generated by rasterizing the point cloud onto a Cartesian grid, where each label is assigned a probability. The process is to iterate over every point in the point cloud, assigning each a fixed probability of drivability, and then accumulating these probabilities, weighted by its confidence, into the corresponding Cartesian cell. The drivability grid is initialized to a drivability of 0 and then filled following: 

\begin{equation}
    D_{c}^{'c} =
    \begin{cases} D_{c}^{c} +
      \lambda_{min} \cdot C_{p}^{c} , & \text{if}\ \textit{curb} \text{ or } \textit{sidewalk} \\ D_{c}^{c} +
      \lambda_{max} \cdot C_{p}^{c}, & \text{if}\ \textit{road}
    \end{cases}
\end{equation}

\noindent where $D_{c}^{'c}$ is the updated drivability of each cell for the channel drivability, $D_{c}^{c}$ is the drivability value before the update, $\lambda_{max}$ and $\lambda_{min}$ are the maximum and minimum parameter probabilities assigned to the different types of points. As an additional rule, \textit{obstacle} points are not assigned probability but instead used as a flag to ignore the cell. After all probabilities are assigned, the drivability of each cell is divided by its accumulated confidence obtaining a weighted-average. The cells that have no point over them receive a probability of 0.5 and a confidence of 0. Figure \ref{fig:cb_drivability} shows the output of this process in grey-scale, where whiter colors represent a higher drivability and darker colors represent lower drivability.

The Confidence grid is generated by rasterizing the point cloud onto a Cartesian grid and accumulating the confidence of each point that falls under the same cell with a limit of 1 following:

\begin{equation}
    C_c^{c} = \min \left(1, \sum_{j = 0}^{N_p} (C_{p}^{c})^j \right )
\end{equation}

\noindent where $N_p$ is the number of points that falls over each cell. The idea behind this is that a high number of reliable points per cell with the same label increases the reliability of the confidence measure. Figure \ref{fig:cb_confidence} shows the produced Confidence grid, where higher confidence is depicted with white and lower confidence with black.

\subsection{Layer Drivability}\label{sec:layer_observation}
The Layer Drivability estimation studies the point cloud's layers, which are the set of points that share the same vertical angle from the LiDAR. The reasoning behind this is to reach a deeper geometrical analysis of the point cloud through studying angular relations between points, in contrast to only using radial relations as the Channel Drivability estimation does.

All points from the same layer form a ring on flat ground. The layer drivability leverages a geometrical analysis of angular relations between adjacent points by computing curvature to find curbs within the ground points identified by the coarse ground segmentation. This feature focuses only on increasing the detection of non-drivable areas that might have been overlooked in the previous drivability estimation, which is why \textit{sidewalk} and \textit{road} points are excluded. 

The geometrical analysis of the layer  starts by discarding the points that have an \textit{obstacle} label. Then a moving mean average filter is applied to the points in order to smooth out noise. After that, the layer is simplified using the Douglas-Peucker algorithm \cite{douglas_peucker} to find the most geometrically relevant points. Once the process to find the most distinctive points has been performed, the curvature of the simplified line is computed and the values that go over a certain threshold $k$ are used to identify \textit{curb} points. The idea behind using curvature to identify curbs is is based on the expectation that a filtered line on the \textit{ground} points of a layer should form a smooth line resembling a circle. Any deviation from this smooth pattern suggests a perturbation in the ground, which strongly indicates a transition between \textit{sidewalk} and \textit{road}.

\begin{figure}[htbp]
\centerline{\includegraphics[width=0.8\linewidth]{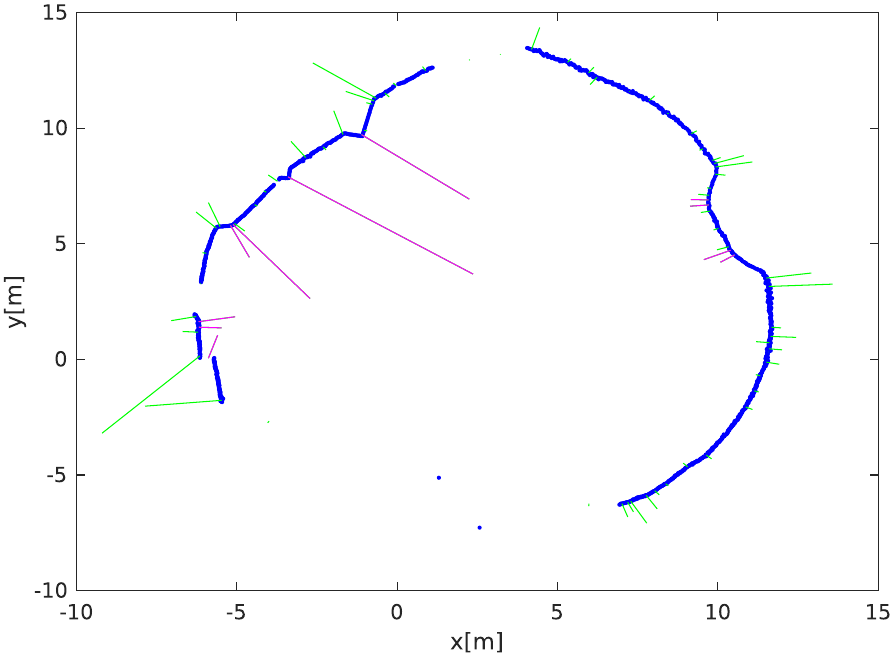}}
\caption{Layer curvature analysis.}
\label{fig:ring_layer}
\end{figure}

This process can be seen in Figure \ref{fig:ring_layer}. There, blue points represent the original \textit{ground} points of a layer, with lines indicating the computed curvature of the simplified points. Magenta lines exceed a certain curvature threshold, while green lines represent the remaining points.

\begin{figure}[!t]
\centering
\subfloat[Layer labels point cloud. Blue represents the points labelled as \textit{curb}.]{\includegraphics[width=0.49\linewidth]{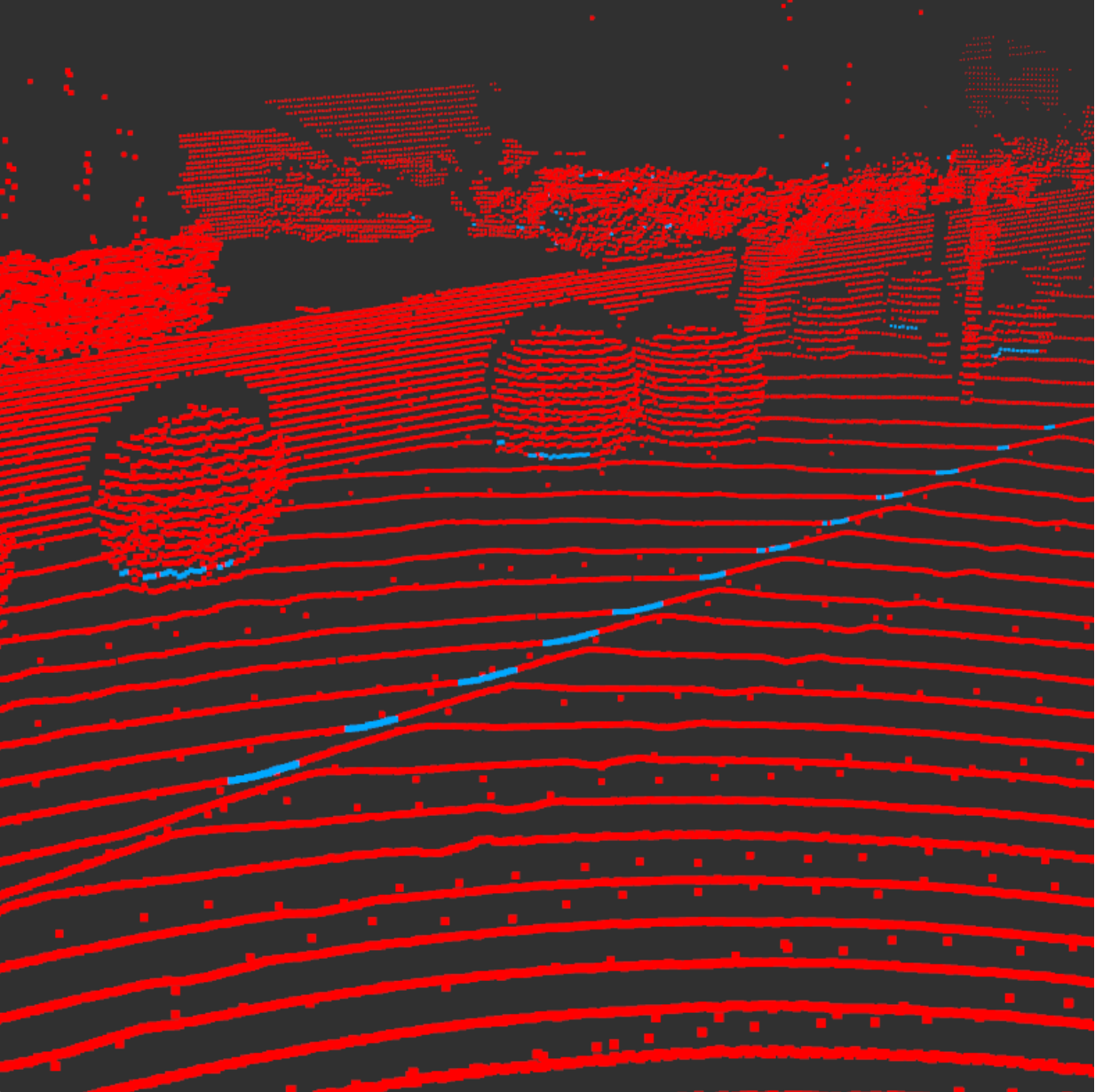}%
\label{fig:layer_pointcloud}} \hfill
\subfloat[Layer confidence point cloud. Higher confidence is represented with colder colors, green in this case, and lower confidence with warmer colors.]{\includegraphics[width=0.49\linewidth]{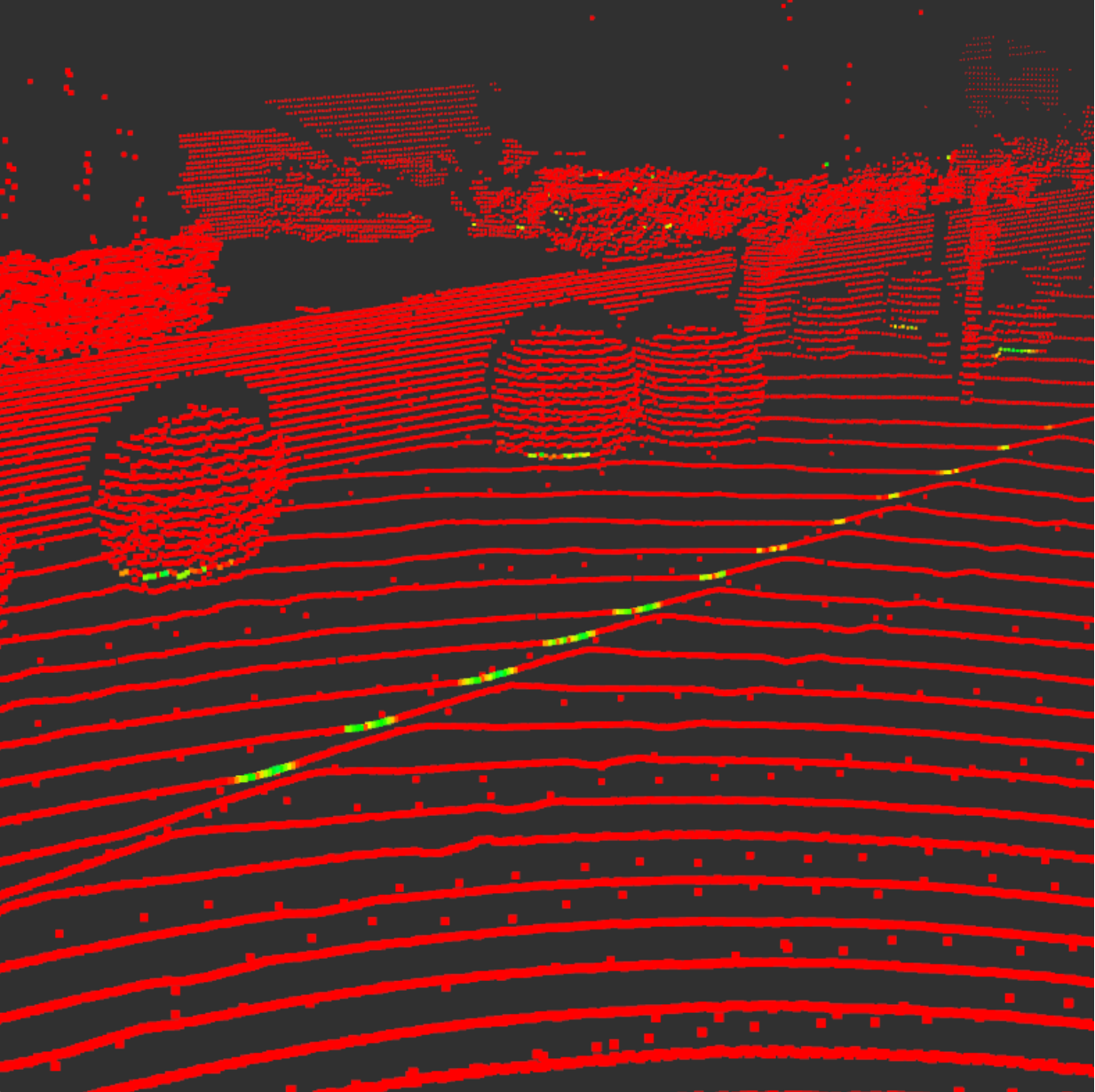}%
\label{fig:layer_pointcloud_confidence}}
\caption{Layer segmented point cloud detail.}
\end{figure}

The curvature analysis examines a simplified line. To extend this analysis to the original set of layer points, the \textit{curb} label is assigned to all points surrounding a simplified point that exceed the curvature threshold. Applying this to all layers in a point cloud produces a layer-labeled point cloud, as shown in Figure \ref{fig:layer_pointcloud}. In there, the blue points represent the \textit{curb} label assigned after the curvature analysis. 

In this drivability estimation, confidence is also computed for each point in the point cloud. It is done by assigning maximum confidence to the layer's point closest to the studied simplified point used for curvature computation, then decreasing it based on the distance from the line. This process follows:

\begin{equation}
    C_{p}^{l} = \phi \cdot \left( 1 - \frac{d_{p,pl}}{r_l} \right)
\end{equation}

\noindent where $d_{p,pl}$ is the distance between the layer point and the simplified \textit{curb} point, $r_l$ is the search radius and $\phi$ is a parameter maximum confidence for the layer drivability. Figure \ref{fig:layer_pointcloud_confidence} shows the computed confidence for each \textit{curb} labeled point. 

Finally, the drivability and confidence grids are produced following:

\begin{equation}
    D_{c}^{'l} =
    \begin{cases}
      D_{c}^{l} -\lambda_{min} \cdot C_{p}^{l} & \text{if}\ \textit{curb} 
    \end{cases}
\end{equation}

\noindent where $D_{c}^{'l}$ is the updated layer drivability of each cell, $D_{c}^{l}$ is the drivability value before the update and $C_{p}^{l}$ is the confidence of each point that falls over the cell. The cells with \textit{curb} points over accumulate negative $\lambda_{min}$ probability of drivability, which is weighted by each cell's confidence to produce the Layer Drivability grid. It is important to note that the drivability grids are initialized to 0.5, and the cell probabilities are capped at a minimum of 0 to prevent negative values. 

\begin{figure}[!t]
\centering
\subfloat[Layer Drivability Grid. Non\-drivable areas depicted in black.]{\includegraphics[width=0.49\linewidth]{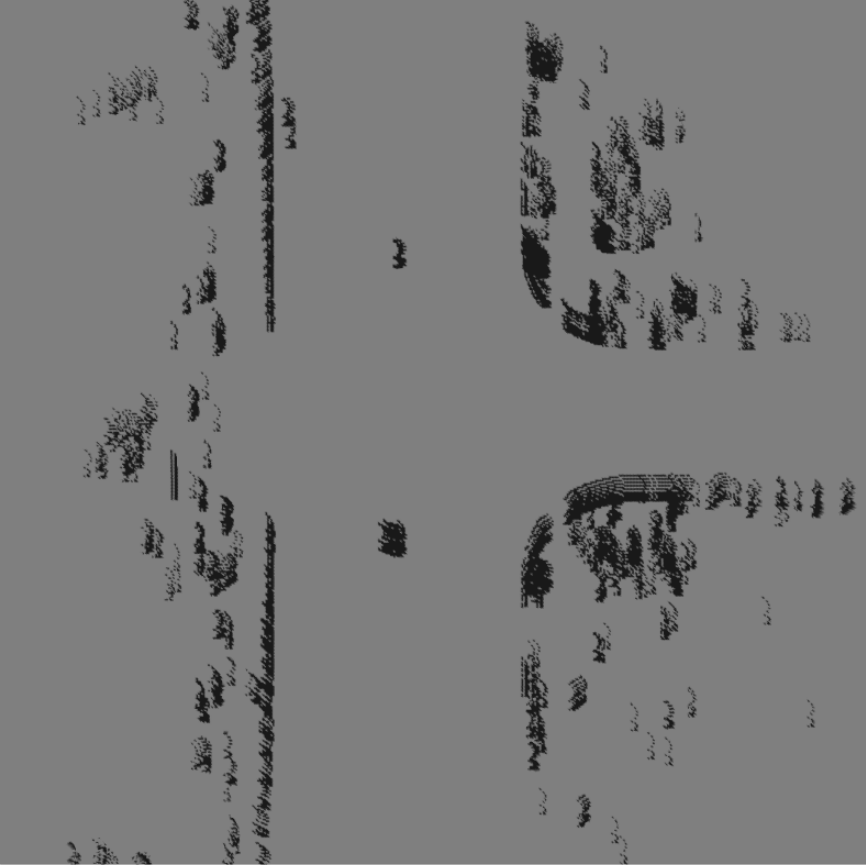}%
\label{fig:layer_drivability}} \hfill
\subfloat[Layer Confidence Grid.]{\includegraphics[width=0.49\linewidth]{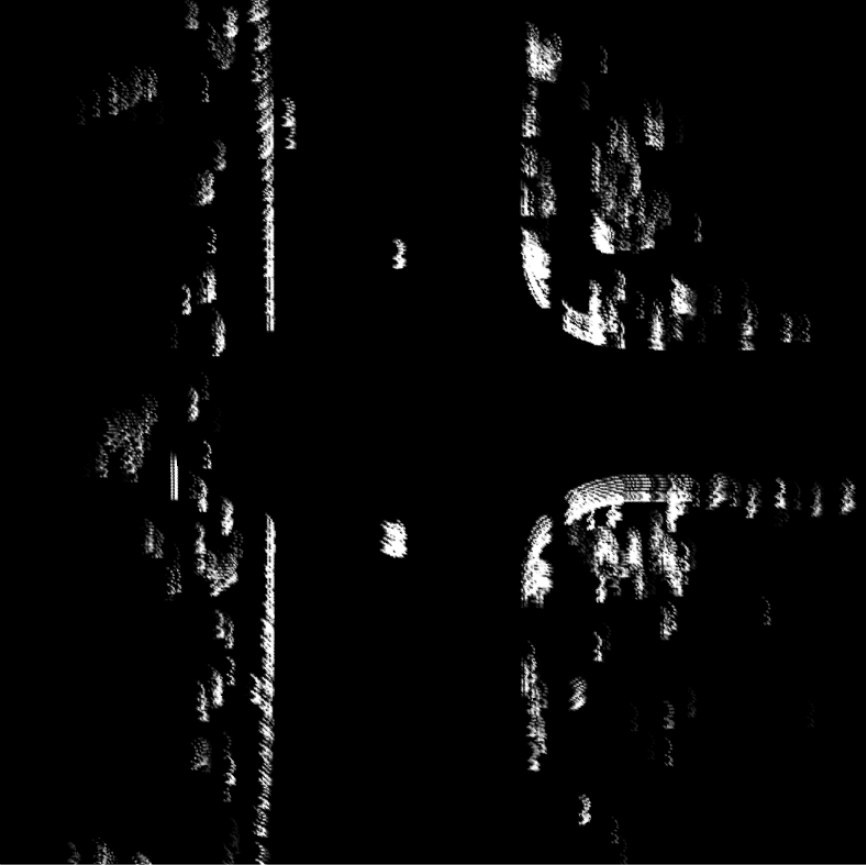}%
\label{fig:layer_confidence}}
\caption{Layer Drivability.}
\label{fig:layer_observation}
\end{figure}

The confidence grid is computed by accumulating confidence in the Cartesian cells that contains \textit{curb} points, with an upper limit of 1 following:

\begin{equation}
    C_c^{l} = \min \left(1, \sum_{j = 0}^{N_p} (C_{p}^{l})^j \right )
\end{equation}

\noindent where $N_p$ is the number of points that fall over a cell. This process produces the grids in Figure \ref{fig:layer_observation}. The Layer Drivability Grid appearing in Figure \ref{fig:layer_drivability} shows that this drivability estimation is able to detect non-drivable areas. Figure \ref{fig:layer_confidence} supports this by having high confidence values, represented in white, in the detected curb features.

\subsection{Angular Drivability}\label{sec:angular_observation}

The Angular Drivability analyses drivable area by checking angular continuity in the ground. As the two previous drivability estimations, it depends on geometry but leverages spatial filtering to fill gaps between LiDAR scans and analyses each area in relation to its neighboring points. 

\begin{figure}[htbp]
\centerline{\includegraphics[width=0.7\linewidth]{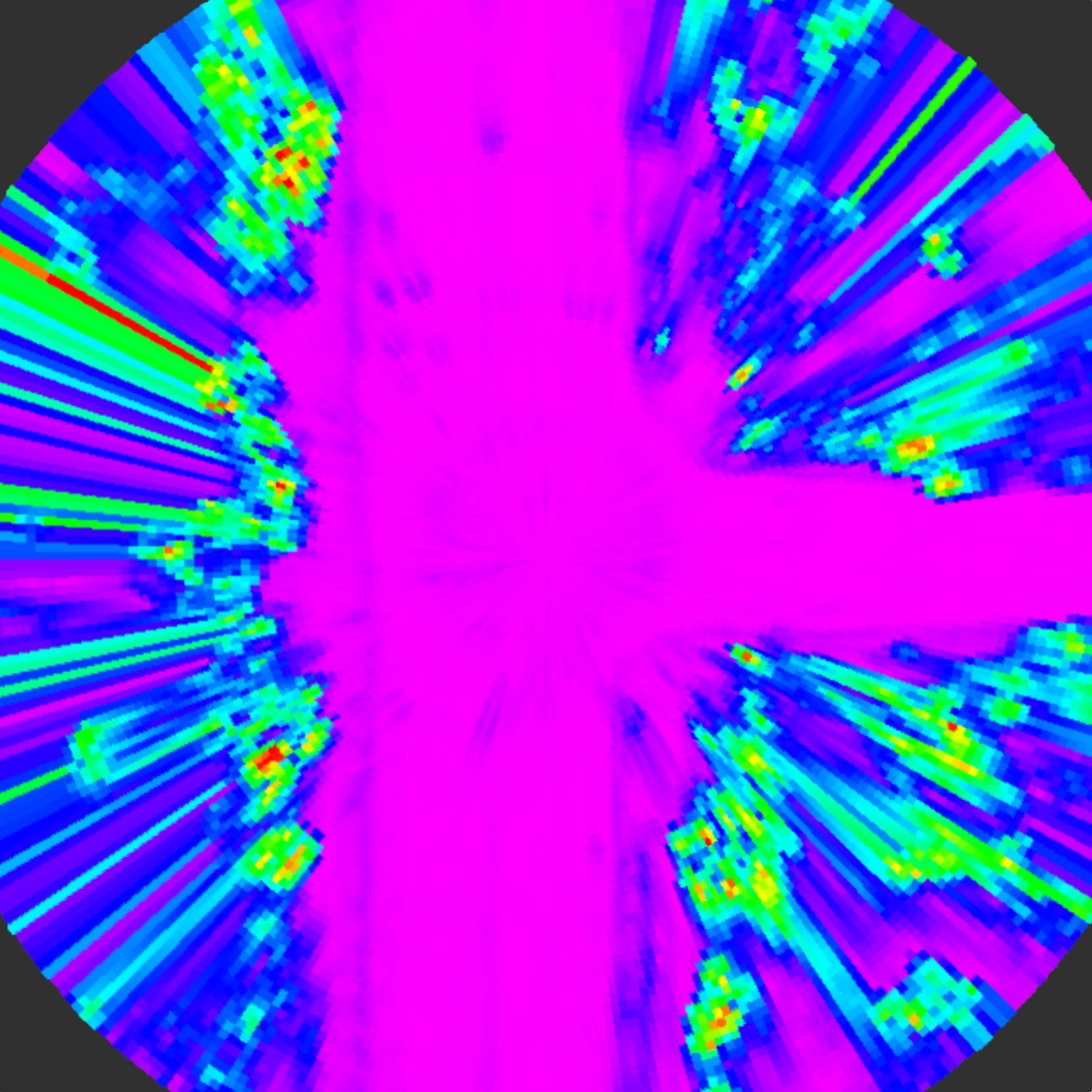}}
\caption{Angular Polar Grid. Bigger local angular differences are represented with warmer colors and lower local angular differences are represented with colder colors.}
\label{fig:angle_polar_grid}
\end{figure}

The drivability estimation is built on top of a grid of angular differences, called Angular Polar Grid. This grid is computed by rasterizing the heights of each point of the point cloud into a polar grid, and then interpolating those observed heights onto the cells that have no observations to create a dense estimated height grid. Next, the normal vectors of the estimated height cells are used to compute a grid of angular differences, referred to as Angular Polar Grid. The Angular Polar Grid can be used to obtain estimations of drivability based on angular continuity and can be seen in Figure \ref{fig:angle_polar_grid}. A more in detail description of this complete process can be found in \cite{logic}.

\begin{figure}[htbp]
\centerline{\includegraphics[width=0.55\linewidth]{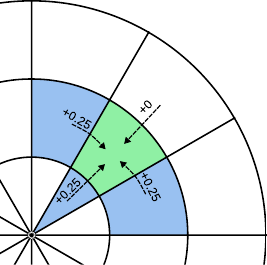}}
\caption{Angular confidence computation.}
\label{fig:angle_confidence_computation}
\end{figure}

Unlike the previous drivability estimations, confidence here is only computed per cell instead of per point. The process is to iterate over the observed height polar grid and check the number of cells with information surrounding each cell. Under the assumption that a higher density of height information would better reflect reality, a higher value of confidence is given to cells with a higher surrounding density of height information. The confidence computation of each cell follows:

\begin{equation}
    C_c^{a} = \min \left(1, \sum_{j=0}^{N_a} \frac{1}{N_c} \right )
\end{equation}

\noindent where $N_a$ is the number of surrounding cells with information and $N_c$ is the total number of surrounding cells. Figure \ref{fig:angle_confidence_computation} shows an example of this computation. 

Here, blue cells have height information, while white cells do not. Additionally, the cells get their confidence penalized linearly with distance to the LiDAR because the observed information becomes more sparse the further away from the sensor. This penalization follows:

\begin{equation}
    C_{c}^{'a} = C_{c}^{a} \cdot \left( 1 - \frac{r_{c}}{r} \right)
\end{equation}

\noindent where $C_{c}^{'a}$ is the updated angular confidence of each cell, $C_{c}^{a}$ is the confidence value before the update, $r_{c}$ is the radial distance of each cell to the center of the grid and $r$ is the radius of the grid.

For later processing and fusion with other grids the polar grid is transformed onto a Cartesian grid using Adaptive Sampling~\cite{adaptive_sampling}. 

\begin{figure}[!t]
\centering
\subfloat[Angular Drivability Grid.]{\includegraphics[width=0.49\linewidth]{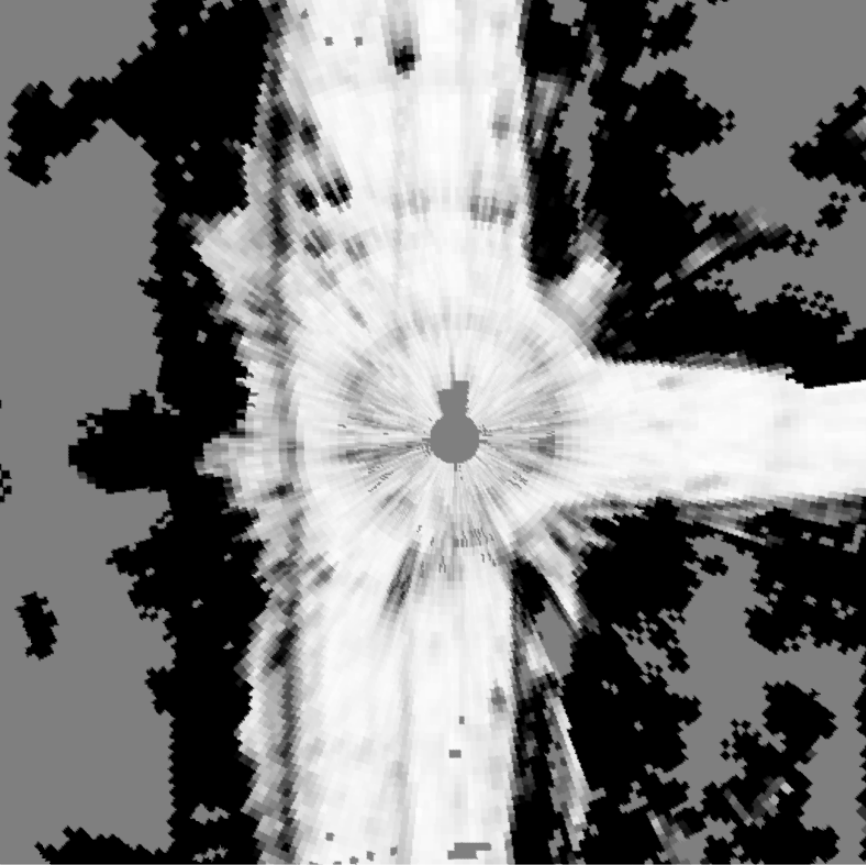}%
\label{fig:ang_drivability}} \hfill
\subfloat[Angular Confidence Grid.]{\includegraphics[width=0.49\linewidth]{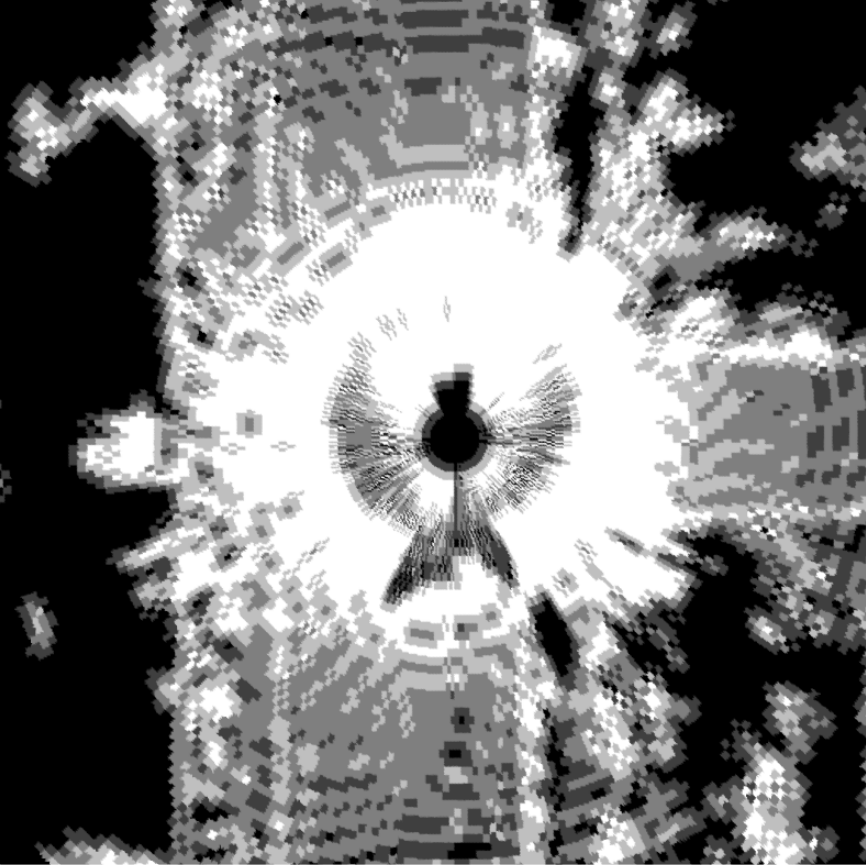}%
\label{fig:ang_confidence}}
\caption{Angular Drivability.}\label{fig:ang_observation}
\end{figure}

The last step in this drivability computation is to generate the drivability grid. The first step in the generation of the drivability grid is to transform the grid of angular differences into probability. This is done using a saturation function based on a straight line equation, optimized through a min-max approach:
\begin{equation}
     D_{c}^{'a} = D_{c}^{a}+\min(\rho_{max},\max(\rho_{min}, m \cdot a + b)) 
\end{equation}
\begin{align}
    m &= \frac{\rho_{min}-\rho_{max}}{a_{max}-a_{min}} & b &= \rho_{max} - m \cdot a_{min}
\end{align}

\noindent where $D_{c}^{'a}$ is the updated angular drivability of each cell initialized to 0, $D_{c}^{a}$ is the drivability value before the update, $a$ is the studied angle and $\rho_{min}$, $\rho_{max}$, $a_{min}$ and $a_{max}$ are probability and angle parameter thresholds, respectively. Finally, as with previous drivability grids, the computed probability is weight-averaged into a grid, and divided by the confidence to produce the grids appearing in Figure \ref{fig:ang_observation}.

\subsection{Intensity Drivability}

The Intensity Drivability estimation uses reflectivity data variation in LiDAR points to infer information about the road. Roads, usually made of asphalt, have an average reflectivity that is perceptibly lower than the elements surrounding it~\cite{certad2022road,ghallabi2018lidar,tatoglu2012point}. In this work, we leverage that information to make an additional drivable area estimation that does not rely on the presence of  geometrical features in the scene. 

\begin{figure}[!htbp]
\centering
\subfloat[Intensity values.]{\includegraphics[width=0.49\linewidth]{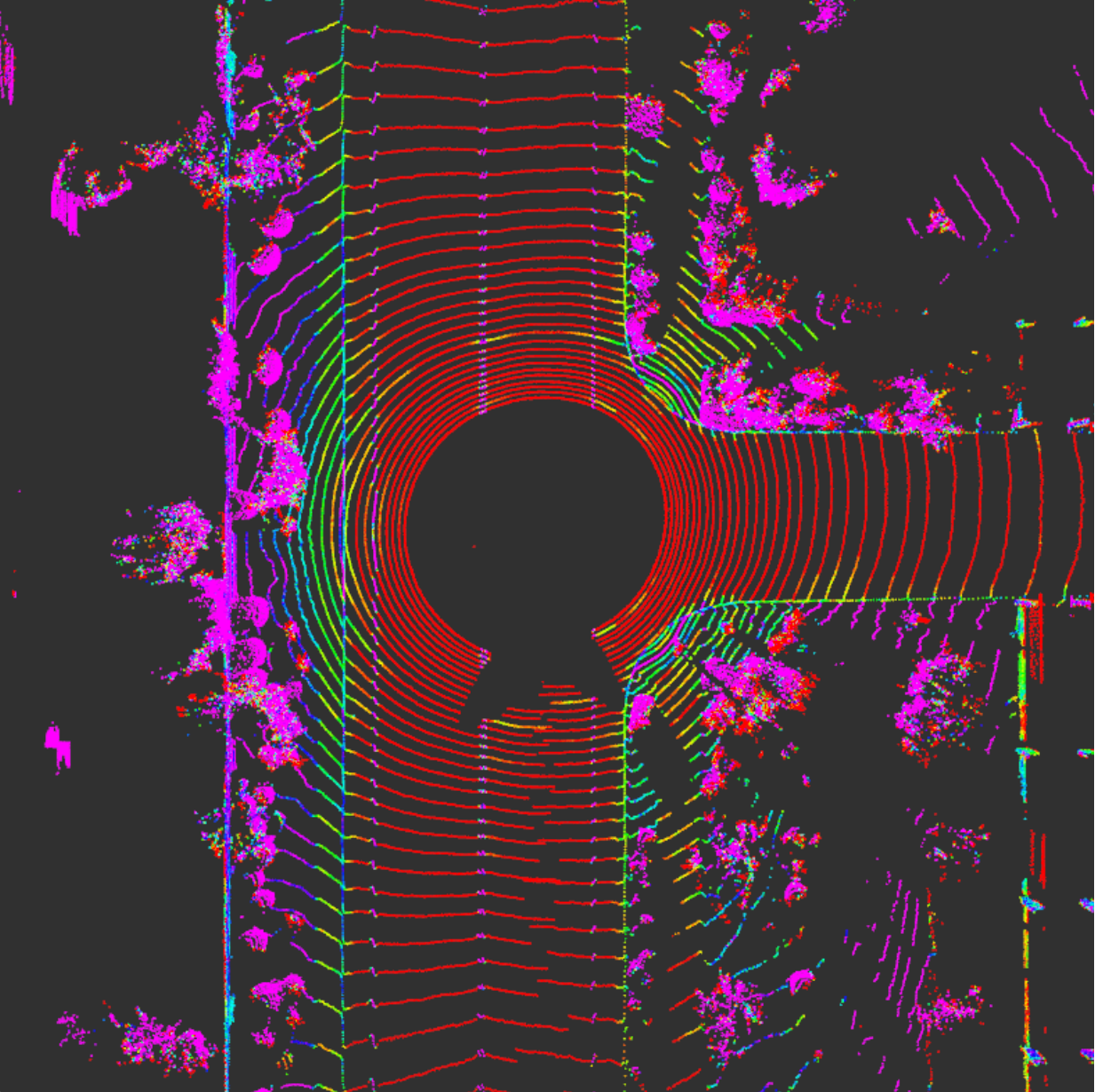}%
\label{fig:intensity_pointcloud}} \hfill
\subfloat[Intensity confidence.]{\includegraphics[width=0.49\linewidth]{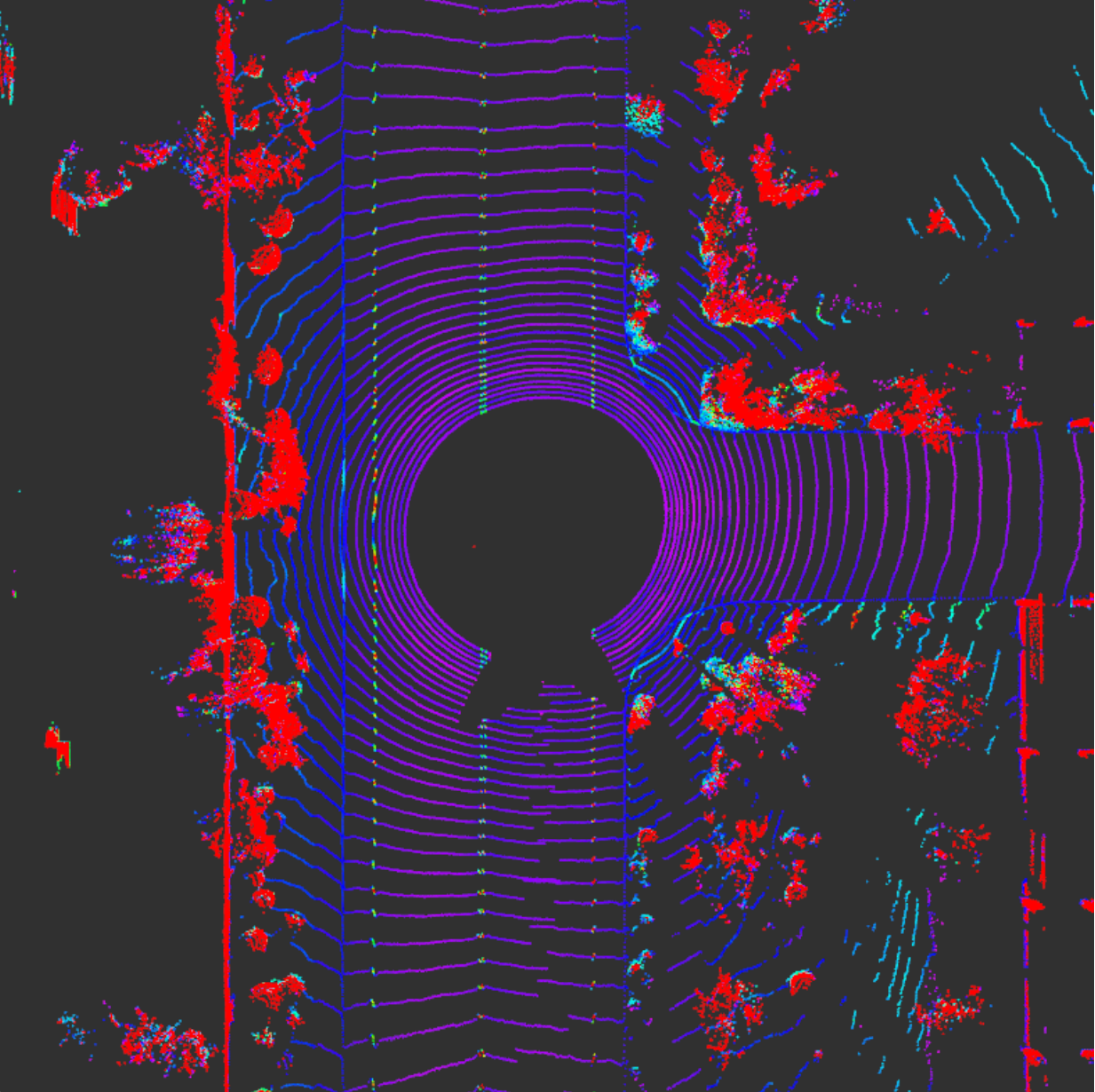}%
\label{fig:intensity_confidence_pointcloud}}
\caption{Intensity point cloud.}
\end{figure}

As opposed to previous estimations, no pre-processing of the information is required; instead, it uses raw intensity values of each point. Figure \ref{fig:intensity_pointcloud} shows an example of a point cloud color-coded with its intensity. There, warmer colors, such as red, represent lower intensity and colder colors, such as magenta, represent higher intensity.

The confidence computation in this drivability estimation is also done for every point in the point cloud. The proposed approach assigns a confidence value of 0 to every point labeled as \textit{obstacle} by the initial ground segmentation process and then applies a reverse confidence mapping. The rationale for that is that elements that are classified as obstacles have widely varying intensities, such as cars of different colors, vegetation, people, traffic lights, etc. The reverse confidence mapping is built by applying to every point of the point cloud the following expression:

\begin{equation}
    C_{p}^{i} =
    \begin{cases}
      1 - I_{p}, & \text{if}\ 0 < I_{p} \leq 1 \\
      0, & \text{otherwise}
    \end{cases}
\end{equation}

\noindent where $C_{p}^{i}$ is the intensity confidence for each point and $I_{p}$ if the intensity value of each point. Note that higher confidence values are assigned to less reflective points and vice versa, as roads usually produce lower intensity values than the rest of the surfaces. The resulting point cloud of intensity confidence values can be seen in Figure~\ref{fig:intensity_confidence_pointcloud}.

Once the confidence of every point has been computed, intensity values are used to generate the drivability and confidence grids. This is done by computing the average intensity of all points labelled as \textit{ground} ($\mu_{g}^{i}$) by the initial ground segmentation algorithm, as well as the average intensity of points labelled as \textit{obstacle} ($\mu_{o}^{i}$). After those two values are computed, the updated probability of drivability $D_{c}^{'i}$ of each grid cell is initialized to 0 and then determined as follows:

\begin{equation}
    D_{c}^{'i} =
    \begin{cases}
       D_{c}^{i} +\lambda_{max}, & \text{if}\ I_{p} < \mu_{g}^{i}  \\
       D_{c}^{i} +\lambda_{min}, & \text{if}\ I_{p} > \mu_{o}^{i}
    \end{cases}
\end{equation}

\noindent where $\lambda_{max}$ and $\lambda_{min}$ are design parameters and $D_{c}^{i}$ is the drivability value before the update. Once every cell has accumulated the weighted probability of the points that fall under it, it is divided by their total accumulated confidence. Anything between the intensity averages is not assigned a probability value. The reason for doing this is to only use values above the average intensity for obstacles and below the average for ground, ensuring that  only the most certain intensity values are used. 

The confidence grid is computed analogously to previous estimations, accumulating all  confidence values per cell, with a maximum value of 1 following:

\begin{equation}
    C_c^{i} = \min \left(1, \sum_{j = 0}^{N_p} (C_{p}^{i})^j \right )
\end{equation}

\begin{figure}[!htbp]
\centering
\subfloat[Intensity Drivability Grid.]{\includegraphics[width=0.49\linewidth]{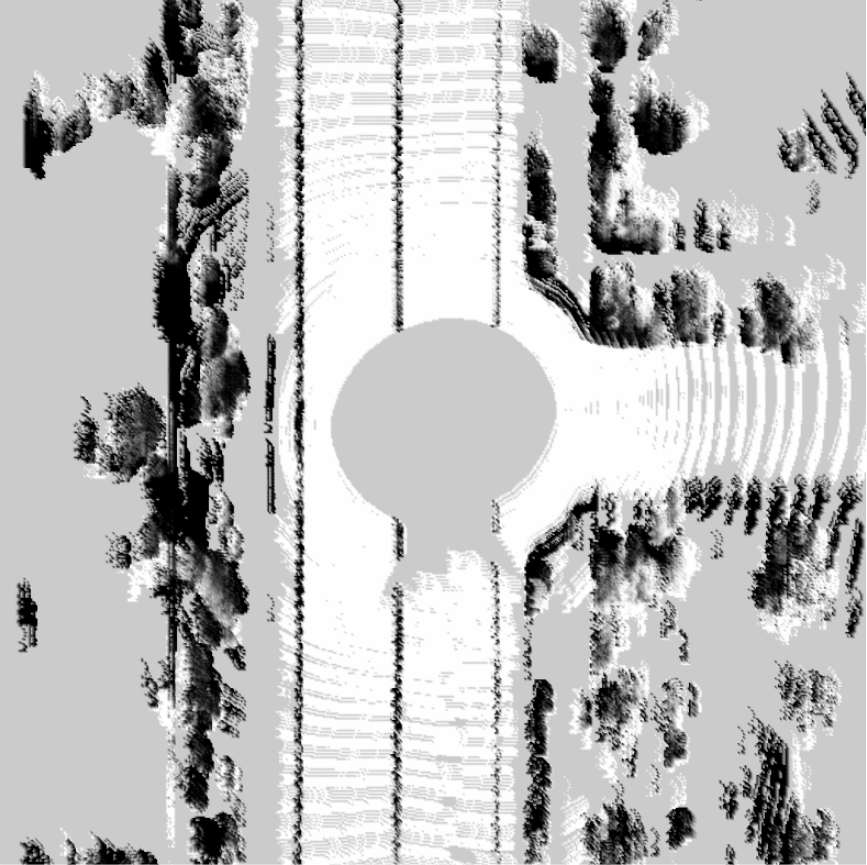}%
\label{fig:int_drivability}} \hfill
\subfloat[Intensity Confidence Grid.]{\includegraphics[width=0.49\linewidth]{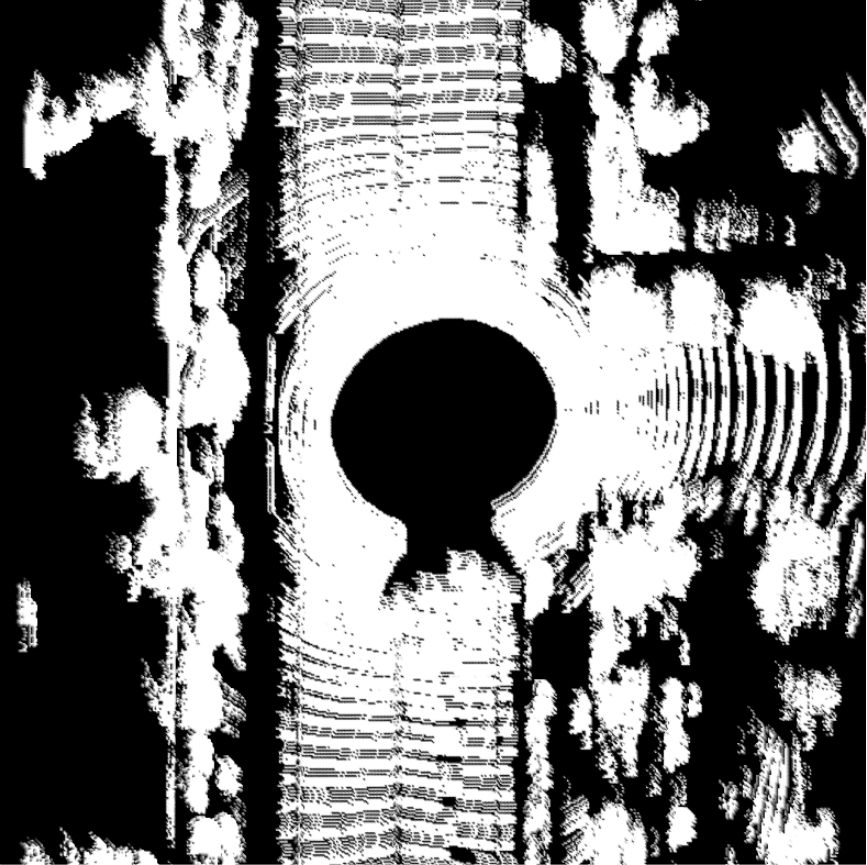}%
\label{fig:int_confidence}}
\caption{Intensity Drivability.}\label{fig:intensity_observation}
\end{figure}

Figure \ref{fig:intensity_observation} shows the resulting Intensity Drivability and Intensity Confidence grids.

\subsection{Fused Drivability}\label{sec:fused_driv}

The four drivability grids introduced in the past sections are fused into a single drivability grid. In order to preserve the knowledge about the areas where reliable drivability has been estimated, the general confidence per cell $C_c$ is computed. Given that opinion accumulation produces a better estimation, it is computed as follows:

\begin{equation}
    C_c = \min \left(1, \sum_{d \in \{c,l,a,i\}} C_c^d \right )
\end{equation}

Then, to generate the general probability of drivability grid $\mathcal{G}^{d}$ the fusion method selected is the Linear Opinion Pool~\cite{adarve2012computing,berger2013statistical}. This process allows to take into account the estimated confidence of each drivability estimation $C_c^d$ to weight the probability of drivability per cell $D_c^d$ to compute the general probability of drivability as follows:

\begin{equation}
    \mathcal{G}^{d} = \frac{\sum_{d \in \{c,l,a,i\}} D_{c}^{d} \cdot C_{c}^{d}}{\sum_{d \in \{c,l,a,i\}} C_{c}^{d}}
\end{equation}

\noindent where the set superscripts $\{c,l,a,i\}$ correspond to channel, layer, angular and intensity, respectively. 

\begin{figure}[!htbp]
\centering
\subfloat[Fused Drivability Grid.]{\includegraphics[width=0.49\linewidth]{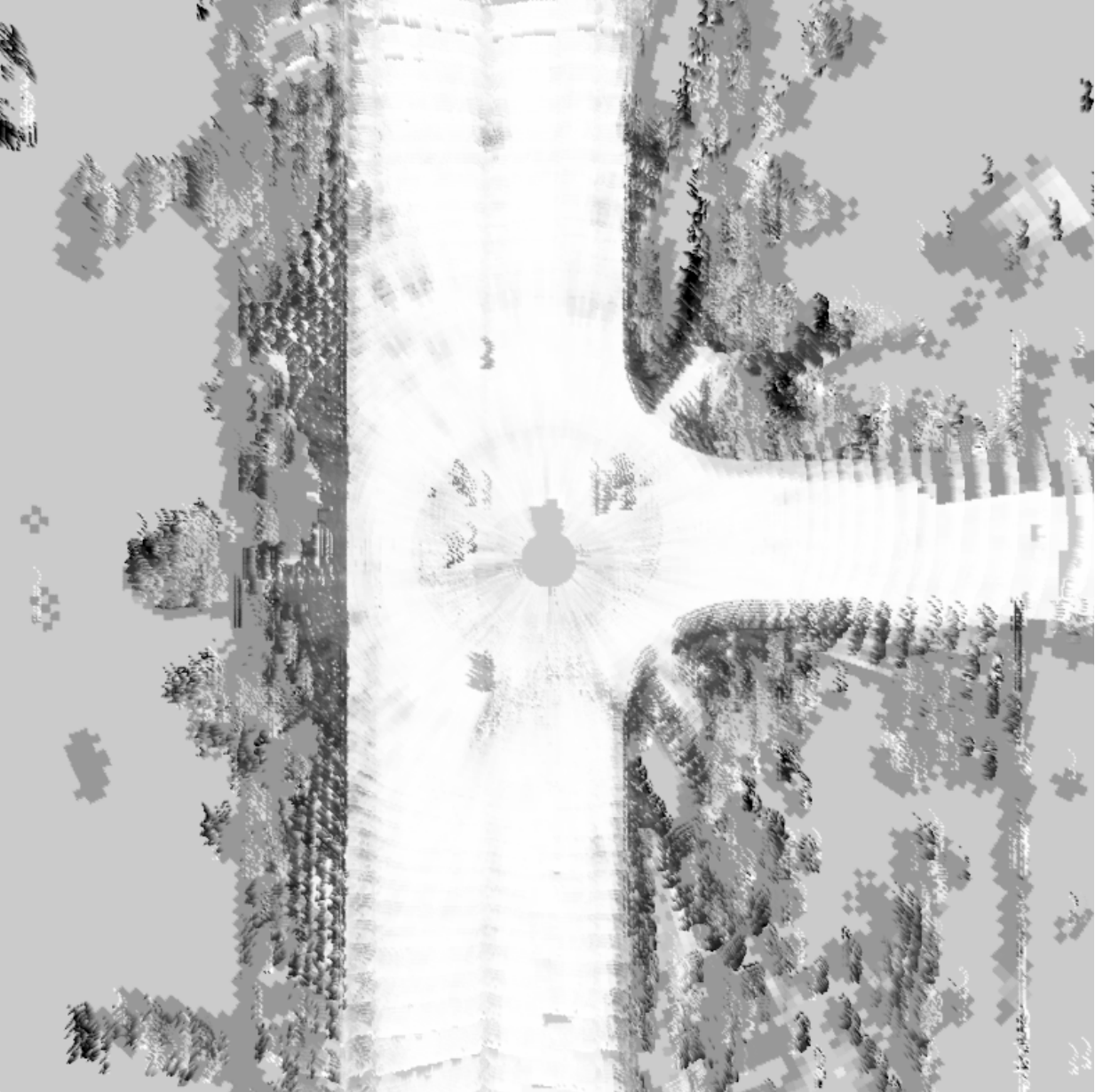}%
\label{fig:fused_drivability}} \hfill
\subfloat[Fused Confidence Grid.]{\includegraphics[width=0.49\linewidth]{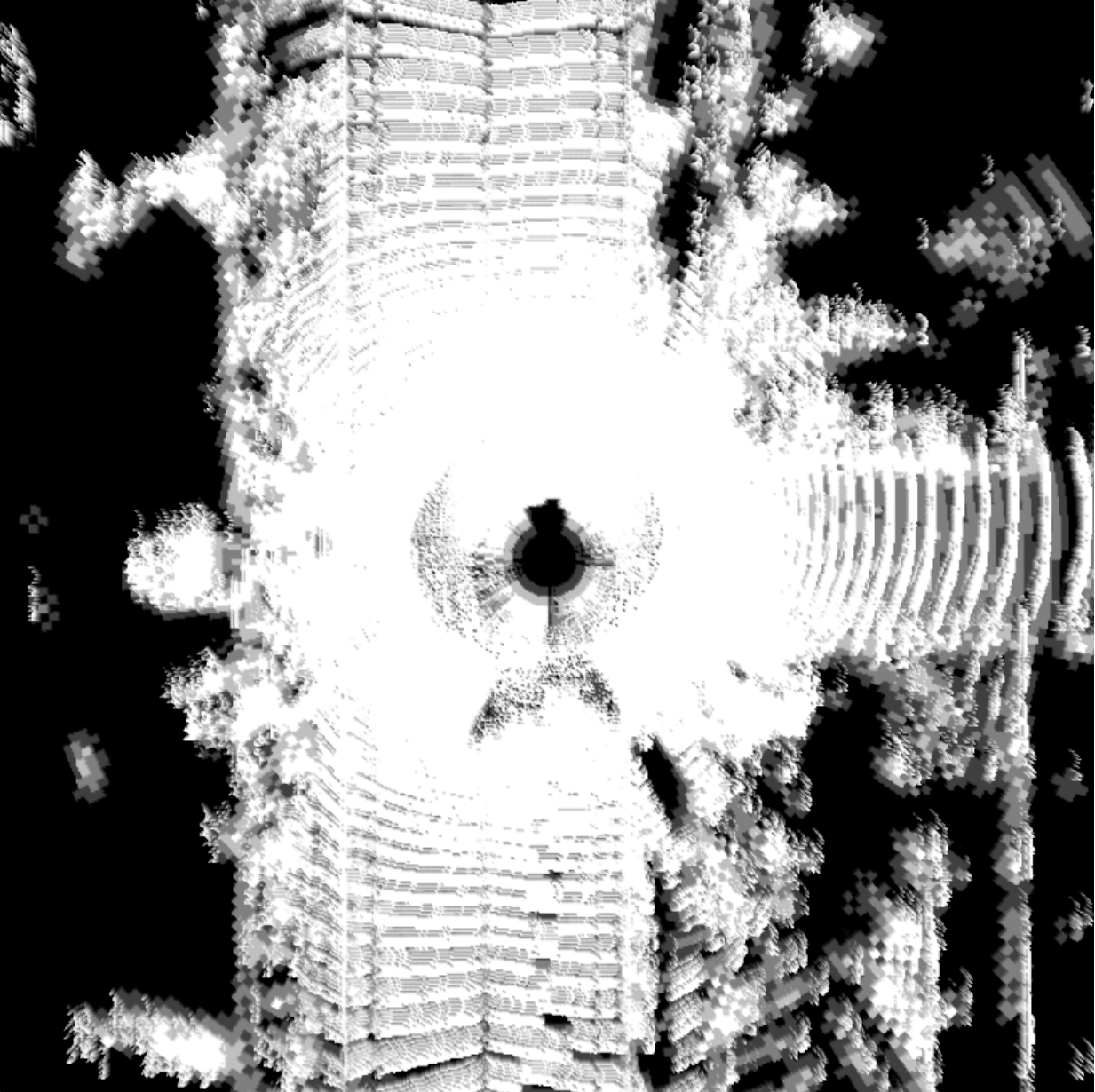}%
\label{fig:fused_confidence}}
\caption{Fused Drivability.}\label{fig:fused_observation}
\end{figure}

Figure~\ref{fig:fused_observation} shows the resulting fused drivability and confidence.

\section{Drivable Dynamic Occupancy Grid}\label{sec:DDOG}

The Drivable Dynamic Occupancy Grid is an environment representation framework responsible for (i)~filtering over time the estimated drivability grid presented in the previous section and (ii)~extending it to estimate the the occupancy space and the obstacles' dynamics.

The proposed DDOG combines the proposal in \cite{richter2020semantic, kurdej2015map} to represent the occupancy space along with drivability features using DST, and the work of \cite{nuss2018random} to perform the filtering over time and estimate the obstacles' dynamics by linking the cell's state with a particle filter. The corresponding steps are detailed in the following sections.

\subsection{DDOG Modeling with Dempster-Shafer Theory} \label{sec:DST}

The DST is a mathematical framework used to combine information from different sources while managing uncertainty. It considers a finite set of hypotheses called the frame of discernment (FoD) and is represented by $\Omega$. The uncertainty of the FoD set is dealt with by attributing a degree of belief based on evidence related to each hypothesis. Belief modelling is done by attributing masses to each possible hypothesis in the power set $2^\Omega$. Therefore, 
for each hypothesis $A \in 2^\Omega$, a mass function $m : 2^\Omega \rightarrow [0, 1]$ is defined. Mass functions are subject to:

\begin{equation}\label{eq:emptyset}
    m(\emptyset) = 0
\end{equation}
\begin{equation}\label{eq:omega}
    \sum_{A \in 2^\Omega} m(A) = 1
\end{equation}
\noindent where $m(A)$ denotes the belief in the hypotheses $A$. 

As introduced earlier, this work extends the common occupancy FoD ($\Omega_o = \{O, F\}$) to introduce drivability information. This extension is formulated as a refinement of the free space:
\begin{equation}
    F \coloneqq \left\{ D, N \right \}   
\end{equation}
\noindent leading to the FoD:
\begin{equation}
    \Omega_{do} = \left \{O, D, N \right \}
\end{equation}
\noindent with power set of possible hypotheses:
\begin{equation}
    2^{\Omega_{do}} = \{ \{O\}, \{D\}, \{N\}, \{D, N\}, \{O, D\}, \{O, N\}, \emptyset, \Omega_{do}\}
\end{equation}
\noindent being:
\begin{itemize}
    \item $\{O\}$: occupied space.
    \item $\{D\}$: free drivable space.
    \item $\{N\}$: free non-drivable space.
    \item $\{D, N\}$: free space with unknown drivability.
    \item $\{\Omega_{do}\}$: unknown state, i.e. either occupied or free.
    \item Hypotheses $\{O, D\}$ and $\{O, N\}$ are not considered as they are conflicting by definition~\cite{steyer2018grid, jimenez2024evidential}.
\end{itemize}

\subsection{Occupancy Computation}\label{sec:occupancy_computation}

Using the last LiDAR scan, a single-shot occupancy grid $\mathcal{G}^{o}$ is calculated, where each cell receives a mass for occupied ($m_{o}(O)$) and a mass for free with unknown drivability ($m_{o}(D, N)$). Following some prior works \cite{adarve2012computing, adaptive_sampling, victor2023evaluacion}, the occupancy around the LiDAR sensor is first modeled using a polar grid and then transformed into a Cartesian grid.

\begin{figure}[htbp]
\centerline{\includegraphics[width=0.9\linewidth]{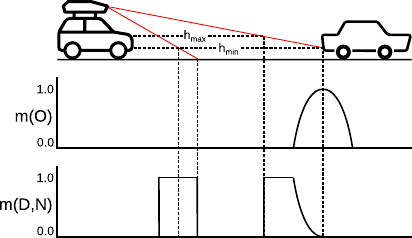}}
\caption{Occupancy Computation.}
\label{fig:occupancy_computation}
\end{figure}

Figure \ref{fig:occupancy_computation} illustrates the occupancy modeled by a single LiDAR beam when hitting an obstacle and when hitting free space.

For each cell $c$ of the polar grid, the occupied mass based on the impact $i$ is computed as follows:
\begin{equation}
    m_{o}^{c, i}(O) = \left \{ 
        \begin{array}{ll}
            \delta_o \cdot \alpha_{occ}, & \text{if } (\ell_i = \text{\textit{obst.}}) \land (h_i < h_{max})\\
            0, & \text{otherwise}
        \end{array}
        \right .
\end{equation}
\noindent being:
\begin{equation}
    \alpha_{occ} = e^{-0.5 \cdot \left(\frac{d_c-d_i}{\sigma_{occ}}\right)^2}
\end{equation}

\noindent where $d_c$ is the distance of the cell's center to the LiDAR sensor, $d_i$ is the distance of the beam impact against the obstacle to the LiDAR sensor and $\sigma_{occ}$ is a standard deviation that defines the uncertainty of the measurement. $\ell_i$ is the obstacle--ground label of the impact and is only used to model occupied space for obstacles, $h_i$ and $h_{max}$ are the impact height and a height threshold parameter used to avoid irrelevant obstacles, such as tree branches or traffic lights. Lastly, $\delta_o$ is a parameter value that models the maximum belief attributed to the occupied space modeled by a single impact.

The free space for each cell is similarly modeled using:
\begin{equation}
    m_{o}^{c, i}(D, N) =
    \begin{cases}
      \delta_f \left(1 - \alpha_{occ}\right), & \text{if } (h_{min} \leq h_c \leq h_{max}) \\ & \ \ \  \land (d_c < d_i) 
      \\
      0, & \text{otherwise}
    \end{cases}
\end{equation}

\noindent where $h_c$ it the height of the cell computed by interpolation between the LiDAR's height and the point of impact's height, whereas $h_{min}$ and $h_{max}$ are threshold height parameters that model the fact that laser beams can pass over or under some objects. 

Since multiple beams may traverse the same polar grid cells, the corresponding masses are combined using the Dempster's rule \cite{shafer1976mathematical}:
\begin{equation}
    \label{eq:Dempster_rule}
    (m_1 \oplus m_2)(A) = \frac{1}{1 - K} \sum_{B\cap C = A} m_1(B) \cdot m_2(C)
\end{equation}
\noindent being:
\begin{equation}
    K = \sum_{B\cap C = \emptyset} m_1(B) \cdot m_2(C)
\end{equation}
\noindent where $A, B, C \subseteq \Omega$ are example hypothesis and $m_1, m_2$ their masses.

\subsection{Occupancy and Drivability Combination}\label{sec:occupancy_drivability_combination}

As introduced in Section~\ref{sec:DST}, the DDOG represents the environment in terms of occupancy and drivability together. Therefore, the drivable grid $\mathcal{G}^{d}$ (Section~\ref{sec:fused_driv}) and the occupancy grid $\mathcal{G}^{o}$ (Section~\ref{sec:occupancy_computation}) are combined into a single grid $\mathcal{G}^{do}$. This combination is accomplished by directly assigning the information of the drivable space to the free space. Therefore, the state of each cell $c$ based on the last LiDAR data is calculated as follows:

\begin{equation}
    \begin{array}{l}
        m_{do}^c(O) = m_{o}^c(O) \\
         \\
        m_{do}^c(D) = m_{o}^c(D, N) \cdot P^c(D) \cdot C^c(D) \cdot \delta_{driv} \\
         \\
         m_{do}^c(N) = m_{o}^c(D, N) \cdot (1 - P^c(D)) \cdot C^c(D)  \cdot \delta_{driv} \\
          \\
         m_{do}^c(D, N) = m_{o}^c(D,N) - m_{do}^c(D) - m_{do}^c(N) \\     
    \end{array}
\end{equation}

\noindent where $\delta_{driv}$ is a parameter within $[0, 1]$ that models the confidence of the computed drivability, controlling the maximum value assigned to free space in both drivable and non-drivable areas. 

\begin{figure}[htbp]
\centerline{\includegraphics[width=0.75\linewidth]{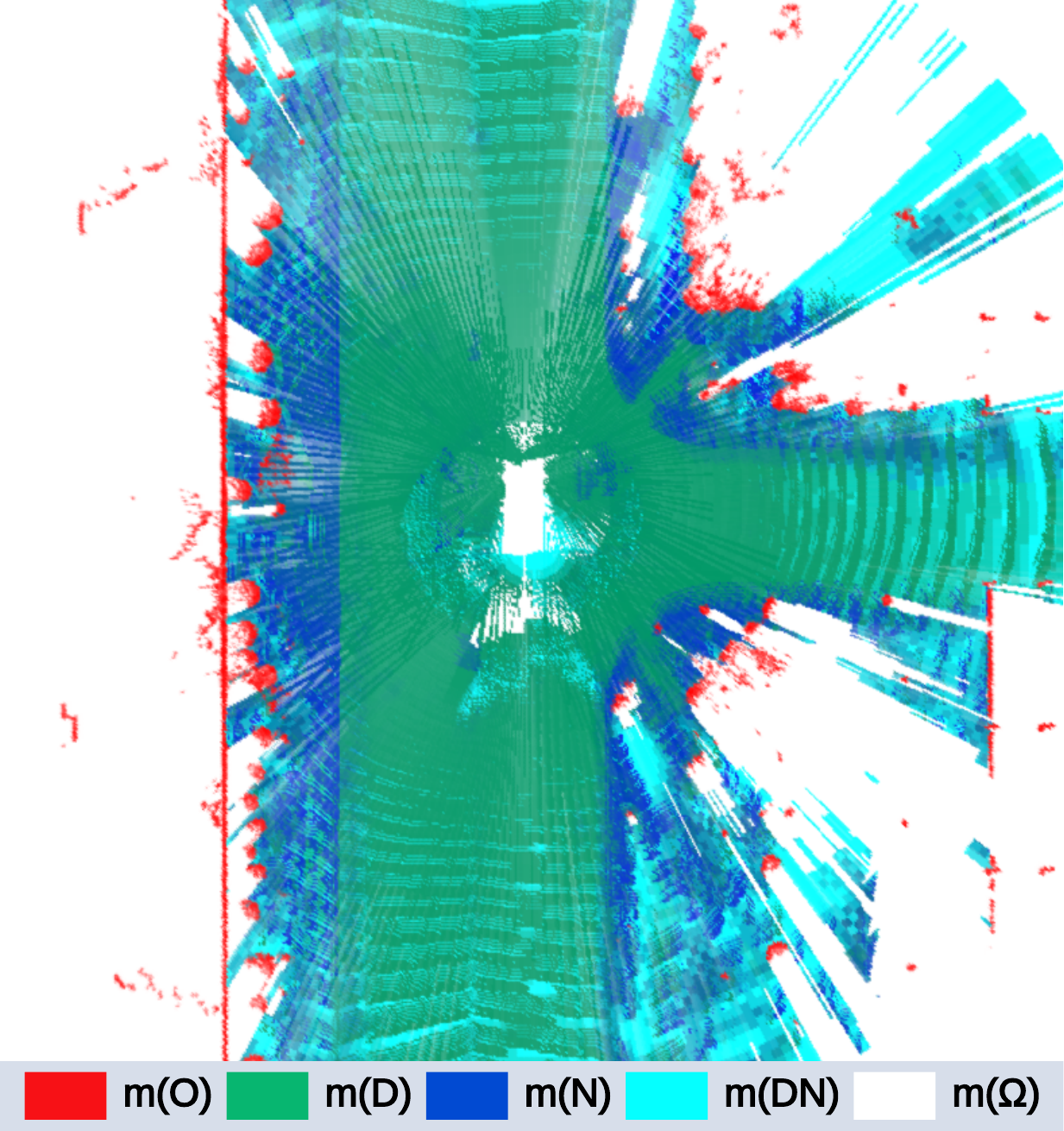}}
\caption{Observed grid of masses.}
\label{fig:observation_fusion}
\end{figure}

The resulting combined grid is shown in Figure~\ref{fig:observation_fusion}, with each mass represented by a specific color. 

\subsection{Filtering Over Time and Dynamic Estimation}\label{sec:dog}

The time-filtering of cell occupancy-drivability states and the estimation of  obstacles dynamics are performed together, following the approach presented in \cite{nuss2018random}. All steps involved remain unchanged, with the exception of extending the original occupancy FoD ($\Omega_{o} = \{O, F\}$) to the proposed occupancy-drivability FoD ($\Omega_{do} = \{O, D, N\}$). A brief introduction to the approach is provided in this section, but an extensive explanation can be found in the work referenced above.

\begin{figure}[htbp]
\centerline{\includegraphics[width=1\linewidth]{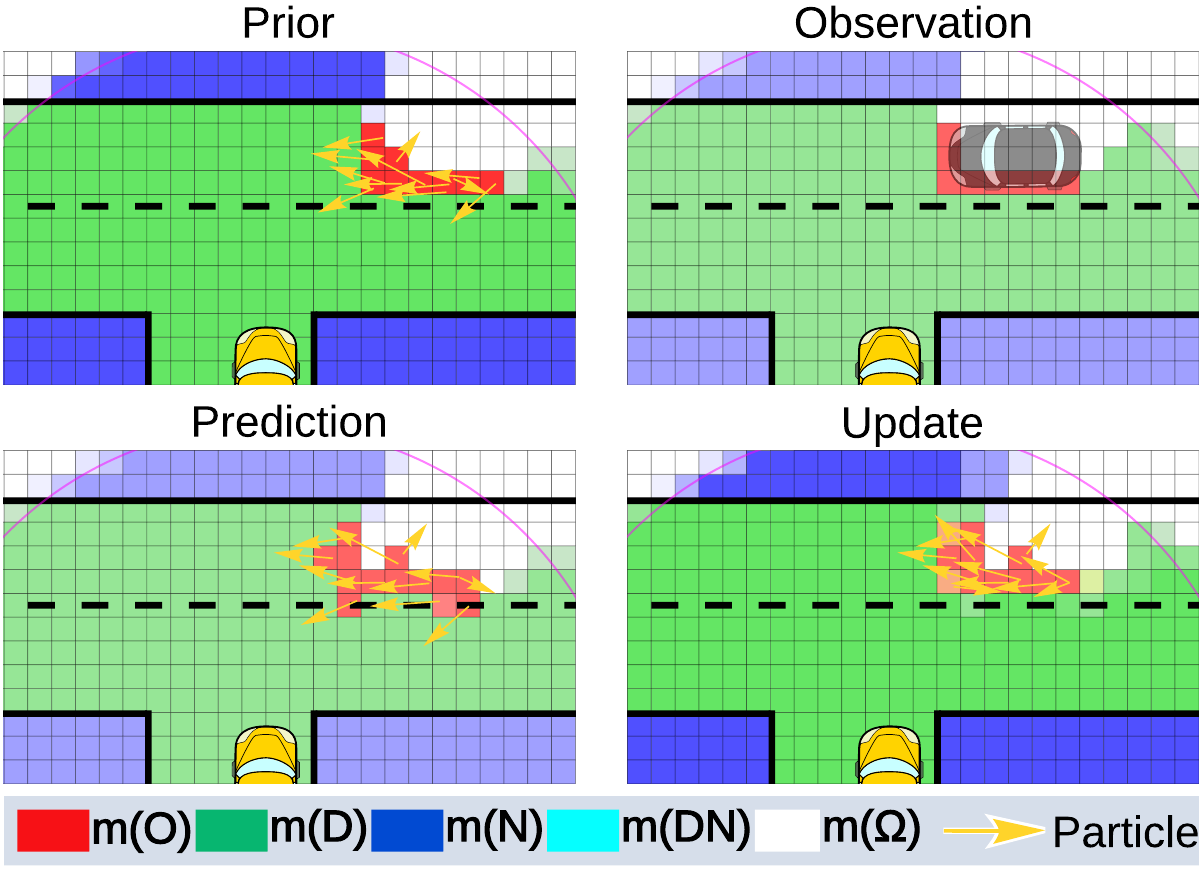}}
\caption{Filtering over time workflow.}
\label{fig:DDOG_example}
\end{figure}

These estimations are achieved through an observation--prediction--update procedure. Figure~\ref{fig:DDOG_example} shows an example of this workflow. The occupancy-drivability state estimation is conducted at cell level in terms of the DST, while the dynamic state is modeled using a particle filter. Both methods are tightly interconnected by matching the occupied mass of the cells with the particles' weights.

The observation method has already been presented in Section~\ref{sec:occupancy_drivability_combination}. Therefore, whenever a new LiDAR scan is available, an observed grid ($\mathcal{G}_{z_k}^{DDOG} = \mathcal{G}^{do}$) modelling the occupancy and drivability of the environment is computed. Then, the grid of the previous iteration $\mathcal{G}_{(k-1|k-1)}^{DDOG}$ is predicted into the instant of the observation, obtaining the predicted grid $\mathcal{G}_{(k|k-1)}^{DDOG}$. This process is conducted separately for the occupied space hypothesis ($\{O\}$) and the free space hypotheses ($\{D\}$, $\{N\}$ and $\{D, N\}$). As occupied space may correspond to dynamic obstacles, its potential displacement is modeled using the particles' movement and the dependencies between their weights and the occupied mass of the cell in which they are located. In contrast, the free space hypotheses are considered static and remain in the same location, with their degree of belief decreasing as time passes since the last iteration.  

Lastly, the updated grid $\mathcal{G}_{(k|k)}^{DDOG}$ at the current instant is obtained by combining the observed grid $\mathcal{G}_{z_k}^{DDOG}$ and the predicted grid $\mathcal{G}_{(k|k-1)}^{DDOG}$ using the Dempster's rule (\ref{eq:Dempster_rule}). The new set of particles is obtained by updating their weights according to the updated occupied mass and performing the resampling and initialization steps. 

\begin{figure}[htbp]
\centerline{\includegraphics[width=0.75\linewidth]{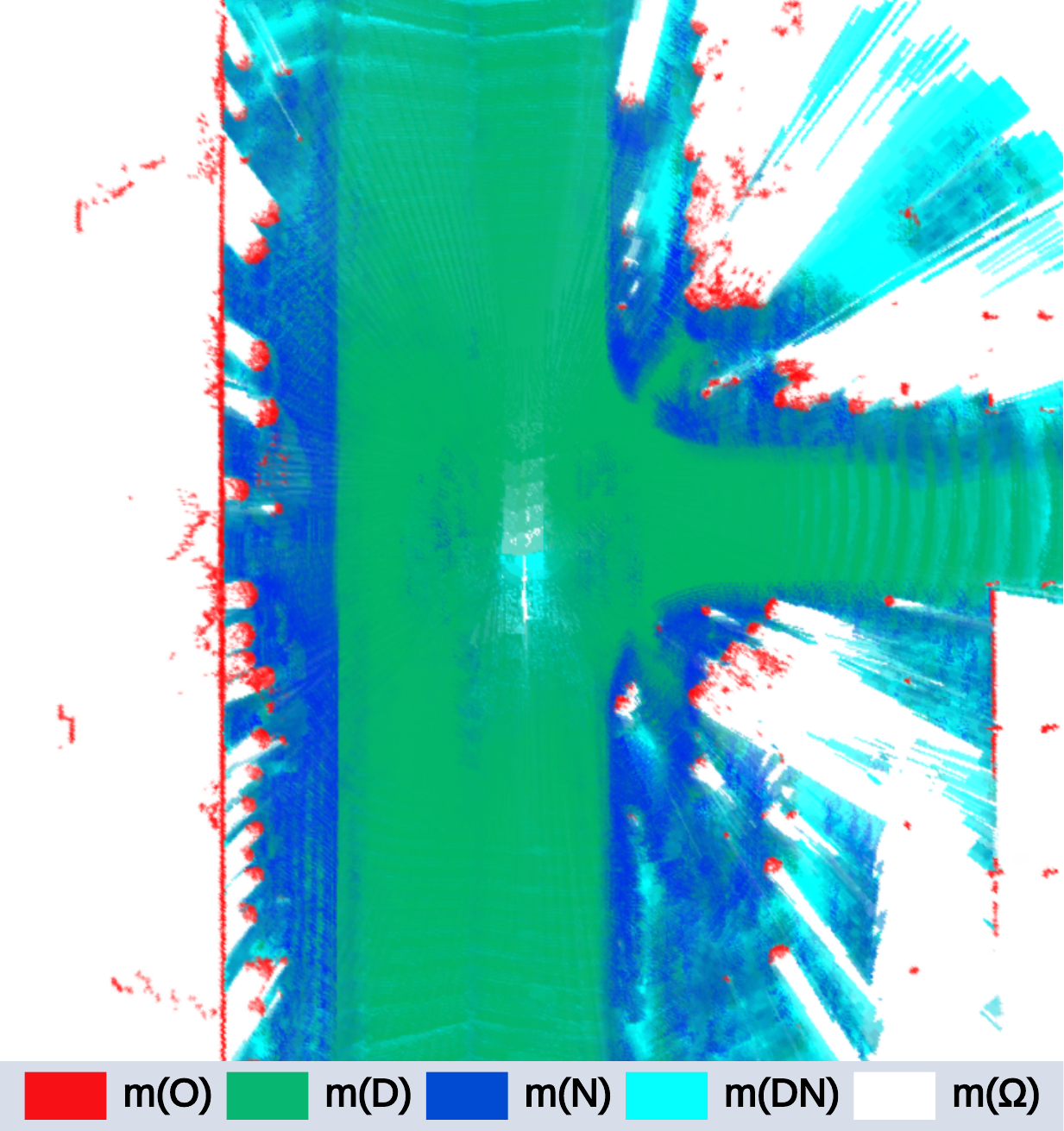}}
\caption{Time-filtered grid of masses.}
\label{fig:observation_fusion_dog}
\end{figure}

Figure~\ref{fig:observation_fusion_dog} shows the grid of masses filtered over time, where information accumulates, increasing  hypothesis belief and filtering out some errors when compared with Figure~\ref{fig:observation_fusion}.

\section{Experiments}\label{sec:experiments}
This section describes the experiments conducted to validate the proposed approach. It is divided in three parts: the description of the chosen dataset, a quantitative analysis that situates the algorithm in the context of its state-of-the-art, and a qualitative analysis that shows results for  drivable area estimation in a set of representative scenarios.

\subsection{Dataset}

The analysis of the algorithm has been performed using the Waymo Perception Open Dataset \cite{waymodataset}. This dataset offers a selection of urban scenes that are  sufficiently challenging in terms of scenario diversity, number of vehicles, and varying weather conditions, allowing for meaningful conclusions to be drawn from the algorithm. The dataset includes a variety of urban and peri-urban areas: downtown districts, peripheral areas, wide multi-lane avenues, narrow bi-directional residential roads, driveways, medians, parking areas, and highly variable traffic levels. The ground truth for detecting drivable area was obtained from the map data included in every sequence of the dataset, which is formed by polylines that define the road boundaries. From the complete sensor set of the dataset only the following was used: all 5 LiDARs, the extrinsic calibration and the ego-vehicle global localization.

The algorithms were evaluated on the complete validation subset of the Waymo Perception Open Dataset. It consists of 202 sequences, each 20 seconds long with 200 sensor frames. This results in a total of 40400 LiDAR frames used for evaluation.

\subsection{Parameters}

In this section, the specific value of the parameters used by the algorithm is presented together with a sensitivity analysis. Table~\ref{tab:parameters} shows the set of parameters that was manually chosen for LOGIC+ and remained fixed for the complete duration of the experiments without adapting them to any specific case. The parameters that have two values correspond to the maximum and minimum respectively. The resolution of the Cartesian grids used by the algorithm was fixed to 0.1 meters and a size of 50x50 meters.

\begin{table}[htbp]
\caption{LOGIC+ parameters.}
\begin{center}
\bgroup
\setlength\tabcolsep{1.7pt}
\begin{tabular}{|c|c|c|c|c|c|c|c|c|c|c|c|c|c|c|c|}
\hline
$s[\degree]$ & $g[m]$ & $\epsilon[m]$ & $\beta$ & $\gamma$ & $\phi$ & $k$ &$\lambda$ & $\rho$ & $a[\degree]$ & $\sigma_{occ}$ & $\delta_{driv}$ & $h[m]$ \\
\hline
 30 & 0.3 & 5 & 0.5 & 5 & 0.5 &0.25 & 0.4/0.9 & 0.4/0.6 & 0/6 & 0.35 & 0.6 &  0.3/0.7\\
\hline
\end{tabular}
\egroup
\end{center}\label{tab:parameters}
\end{table}

In order to show how parameter variations affect performance a Monte Carlo-based parameter sensitivity analysis was conducted by sampling several key parameters and evaluated their performance in the Waymo scenes. The experiment consisted in randomly varying the parameters while collecting precision/recall curves. The parameters chosen were one per drivability estimation: the slope threshold $s$ for the Channel Drivability, the curvature threshold $k$ for the Layer Drivability, the maximum angle threshold $a_{max}$ for the Angular Drivability and the overall drivability confidence $\delta_{driv}$ for the complete algorithm. There was no parameter selected for the Intensity Drivability because it changes dynamically depending on the overall intensity of the scene and does not depend on any fixed threshold. These four parameters were selected to have a wide representation of the algorithm while maintaining test feasibility.

The parameters were sampled from a truncated normal distribution between a maximum and a minimum value and a sigma of 20\% of the range. The truncated normal was selected to avoid meaningless parameter values such as negative curvatures or angles, or above 1 possibilities. The slope threshold $s$ varied between 15 and 45 degrees following the guidelines presented in~\cite{channel_based}. The curvature threshold $k$ ranged between 0 and 1 $m^{-1}$, spanning cases from a straight line to the curve of a circle with radius 1 meter. The maximum angle threshold $a$ was sampled between 1 and 10 degrees, because the Angular Drivability is the product of spatial filtering (see Figure~\ref{fig:angle_polar_grid}), leading to relatively subtle angular gradients. Finally, the drivability confidence $\delta_{driv}$ varied between 0.5 and 1, covering scenarios from low confidence, yielding slower DOG convergence, to very high confidence, that reacts fast but may introduce noise.

\begin{figure}[htbp]
\centerline{\includegraphics[width=\linewidth]{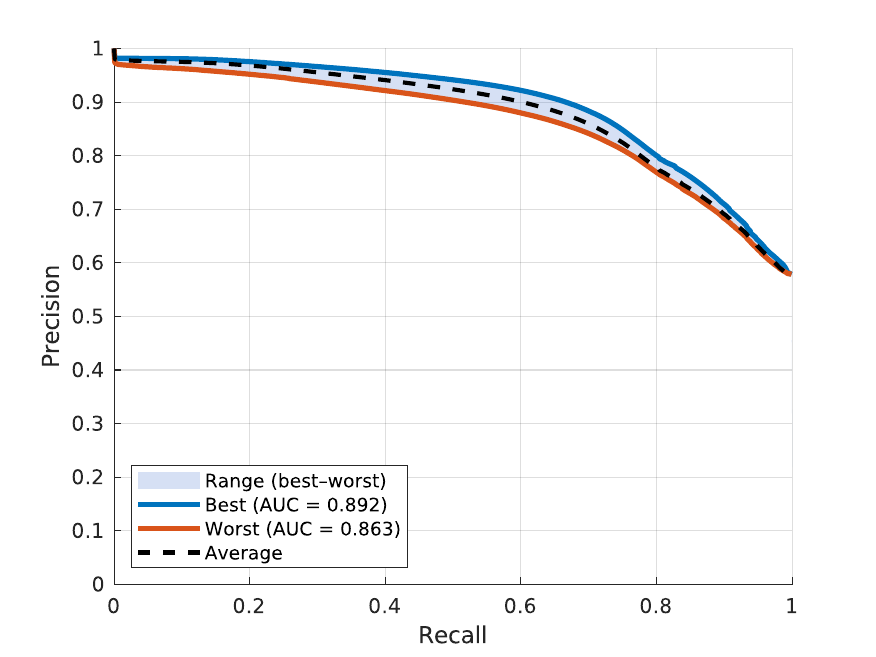}}
\caption{Parameter sensitivity analysis.}
\label{fig:precision_recall}
\end{figure}

From these four parameters, 1000 values were sampled and executed on 50 randomly selected Waymo scenes. Then, the precision and recall curves were computed by averaging every sequence for each parameter subset. Figure~\ref{fig:precision_recall} shows the best and worst precision/recall curves determined by Area Under Curve (AUC) and the average of every curve computed.

The analysis shows that the area between the best and worst curves remains relatively constant and constrained with an AUC spread of roughly 3\%. This means that the algorithm is robust to parameter changes while producing consistent drivable area estimations. The operating knee between precision and recall occurs around 0.8 consistently across curves, which is coherent with the quantitative analysis presented below. The average precision/recall curve lies centrally within the variability band which further supports the claims of robustness for the algorithm.

\subsection{Quantitative Analysis}

This section details the quantitative experiments carried out to validate the proposed method (LOGIC+). Three main experiments are included in this section: a comparison against state-of-the-art methods that aims to put the algorithm in context, an ablation study that is used to examine the influence of each of the proposed drivability estimations on the final result of LOGIC+ and a processing time study of the proposed framework to provide computational context.

The metrics chosen for the analysis of the algorithm's performance are: Precision (\textbf{PRE}), Recall (\textbf{REC}), F-measure (\textbf{F1}) and Balanced Accuracy (\textbf{B-ACC}).

\subsubsection{Comparison study}

The proposed method is compared against two state-of-the-art methods: LOGIC~\cite{logic} and Rangenet++~\cite{rangenet++}.

LOGIC, our previous work, is a LiDAR-only non-learning-based algorithm that demonstrated strong performance on the selected dataset. Also, it serves as a baseline to understand the improvement of the proposed algorithm. Rangenet++ is a state-of-the-art learning-based algorithm that is selected to represent the other major taxonomical family in drivable area estimation algorithms. LOGIC's parameters were manually tuned for optimal performance in the dataset, based on our previous experience with it. Rangenet++ was trained on the Waymo training subset using a random 80/20 split and validated using a random 80/20 split on the remaining data. The Waymo training subset is formed by 798 sequences with 40 fully labeled LiDAR frames each. In total, 31920 fully labeled LiDAR frames were used for training the Rangenet++ network. For comparison, Rangenet++ was rasterized onto an occupancy grid and filtered over time, as it was done for comparison in~\cite{logic}.

Two experiments were conducted to compare LOGIC+ with other algorithms. One measured the metrics on every cell in the grid for a general evaluation, and the other measured only the cells with direct LiDAR hits,  without accumulating them over time. The motivation for the latter is to focus on the cells that have information and remove the metric penalty from unknown space, which covers a significant part of the grid. The performance metrics were computed for every frame of the Waymo validation set and then averaged.

The results of the general experiment can be seen in Table~\ref{tab:quantitative_analysis}. LOGIC+ shows a stronger ability to detect drivable area, achieving the highest F1 score among the three algorithms. Both Precision and Recall metrics are slightly under the category leader, but remain close enough to have a better overall performance. A relatively high Recall value illustrates a reasonable speed in converging to drivability. The Balanced Accuracy values show good performance in all three algorithms, with LOGIC+ holding a slight advantage, demonstrating its ability to correctly discern over conflicting classes.

\begin{table}[htbp]
\caption{Drivable area estimation performance analysis.}
\begin{center}
\begin{tabular}{|c|c|c|c|c|}
\hline
\textbf{} & \textbf{PRE}& \textbf{REC}& \textbf{F1}&\textbf{B-ACC}\\
\hline
\textbf{RANGENET++}& 0.767 & \textbf{0.768}  & 0.749 & 0.795 
\\ 
\hline
\textbf{LOGIC}& \textbf{0.893} & 0.708 &  0.777 & 0.817\\
\hline
\textbf{LOGIC+}& 0.851 & 0.762 & \textbf{0.794} & \textbf{0.829}
\\
\hline
\end{tabular}
\end{center}\label{tab:quantitative_analysis}
\end{table}

The second experiment conducted was to measure the selected metrics only on grid cells that have LiDAR hits over them. The results of this experiment can be seen in Table~\ref{tab:quantitative_analysis_obs}.
As expected, removing the effect of unseen area leads to an improvement in the overall metrics for both LOGIC+ and LOGIC. Rangenet has some mixed results due to losing the accumulation over time, which previously served as a filter to reduce occasional noise in the network output. The other two algorithms obtain linear increases that maintain the difference between them. 

\begin{table}[htbp]
\caption{Drivable area estimation performance analysis in observed cells.}
\begin{center}
\begin{tabular}{|c|c|c|c|c|}
\hline
\textbf{} & \textbf{PRE}& \textbf{REC}& \textbf{F1}&\textbf{B-ACC}\\
\hline
\textbf{RANGENET++}&  0.763& 0.807 & 0.771 & 0.771 \\
\hline
\textbf{LOGIC}& \textbf{0.901} & 0.785 &  0.832 & 0.834\\
\hline
\textbf{LOGIC+}& 0.881 & \textbf{0.833} & \textbf{0.851} & \textbf{0.845}
\\
\hline
\end{tabular}
\end{center}\label{tab:quantitative_analysis_obs}
\end{table}

\subsubsection{Ablation Study}
To validate that the combined approach outperforms individual drivability estimations and to better understand the impact of each one, an ablation study was conducted in two parts. First, each component of the algorithm was studied in isolation to assess its specific performance. Second, each component was systematically omitted to measure the performance degradation caused by their abscence. The metrics were then applied in the same manner than in the previous section. 

\begin{table}[htbp]
\caption{Ablation study results.}
\begin{center}
\begin{tabular}{|c|c|c|c|c|c|}
\hline
\textbf{} & \textbf{PRE}& \textbf{REC}& \textbf{F1}&\textbf{B-ACC}\\
\hline
\textbf{CHAN} & 0.791 & \textbf{0.772} & 0.766 & 0.802 \\
\hline
\textbf{CHAN+LAYER} & 0.822 & 0.742 & 0.766 & 0.806 \\
\hline
\textbf{ANG} & 0.825 & 0.712 & 0.747 & 0.783 \\
\hline
\textbf{INT} & 0.772 & 0.756 & 0.750 & 0.793 \\
\hline
\textbf{LOGIC+}& \textbf{0.851} & 0.762 & \textbf{0.794} & \textbf{0.829}\\
\hline
\end{tabular}
\end{center}\label{tab:ablation}
\end{table}

Table~\ref{tab:ablation} shows the results of using only Channel Drivability (CHAN), Channel plus Layer Drivability (CHAN+LAYER),  Angular Drivability (ANG), Intensity Drivability (INT) and the complete algorithm (LOGIC+). The reason behind showing the values of the Channel and Layer Drivability together is because the Layer Drivability estimation only produces proposals for non-drivable area and would not be comparable to the rest. The table shows that the Precision, F1 and Balanced Accuracy values are highest when all drivability estimations are used together. Channel Drivability has a higher recall than the full LOGIC+, possibly due to  more conservative drivability estimations (e.g. angular), which lowers the overall metric. Channel plus Layer Drivability shows an increase in precision and a decrease in recall when compared to Channel alone. This is expected because Layer Drivability estimation only detects non-drivable area, which decreases false positives and increases false negatives of drivable area.

Table~\ref{tab:substractive_ablation} shows the second ablation study that now approaches the experiment by systematically omitting one component at a time. In the table, each row corresponds to the performance of LOGIC+ without (w/o) each drivability. The results show that the least degradation occurs when intensity drivability is excluded. This effect may stem from the precision deterioration caused by poor intensity information and reflected by a high precision value of 0.820. The worst performance in the study comes from omitting the Channel Drivability, which is coherent with the best isolated F1 value in Table~\ref{tab:ablation}. It is also relevant to point out that the best recall value appears when running the algorithm without the Angular Drivability. This effect may result from the absence of angular confidence tied to radial distance which reduces reliability and causes more area to be marked as drivable, thereby increasing recall. Nevertheless, the algorithm still performs at its best when having the four drivabilities working together in the complete LOGIC+. 
\begin{table}[htbp]
\caption{Subtractive ablation study results.}
\begin{center}
\begin{tabular}{|c|c|c|c|c|c|}
\hline
\textbf{} & \textbf{PRE}& \textbf{REC}& \textbf{F1}&\textbf{B-ACC}\\
\hline
\textbf{w/o CHAN} & 0.759 & 0.800 & 0.767 & 0.803 \\
\hline
\textbf{w/o LAYER} & 0.756 & 0.827 & 0.777 & 0.811 \\
\hline
\textbf{w/o ANG} & 0.730 & \textbf{0.842} & 0.768 & 0.804 \\
\hline
\textbf{w/o INT} & 0.820 & 0.781 & 0.788 & 0.822 \\
\hline
\textbf{LOGIC+}& \textbf{0.851} & 0.762 & \textbf{0.794} & \textbf{0.829}\\
\hline
\end{tabular}
\end{center}\label{tab:substractive_ablation}
\end{table}

\subsubsection{Processing Time Study}

To provide context on the computational cost of the proposed framework, a processing time study is presented here. The algorithm has been implemented in single-threaded C++11 and the experiments have been carried on an Intel(R) Core(TM) i9-14900 CPU with 64GB of RAM and no GPU. Table~\ref{tab:processing_time} shows the results of this experiment. The columns correspond with the grid resolution chosen (\textbf{R}), the number of LiDARS used (\textbf{Ls}), the time spent in Ground Segmentation (\textbf{GS}, Section~\ref{sec:ground_segmentation}), the time spent in Drivability Computation (\textbf{DC}, Section~\ref{sec:observation_generation}), the time spent in the Dynamic Drivable Occupancy Grid (\textbf{DDOG}, Section ~\ref{sec:DDOG}), the overall time and the F1 performance metric. The time per frame was recorded for all sequences of the Waymo validation dataset and averaged. The analysis has been conducted with two different resolution settings, using both the full five LiDARs available in the Waymo dataset and, alternatively, only the top and densest LiDAR. For every experiment 4.000.000 particles were used.

\begin{table}[h]
\caption{Processing time study results.}
\centering
\resizebox{\columnwidth}{!}{%
\begin{tabular}{|c|c|c|c|c|c|c|}
\hline
\multicolumn{1}{|l|}{\textbf{R[m]}} & \multicolumn{1}{l|}{\textbf{Ls}} & \textbf{GS[ms]} & \textbf{DC[ms]} & \textbf{DDOG[ms]} & \textbf{All[ms]} & \textbf{F1} \\ \hline
0.1 & 5 & 2.066 & 43.582 & 454.730 & 500.380 & 0.794 \\ \hline
0.2 & 5 & 2.075 & 26.907 & 422.050 & 451.030 & 0.777 \\ \hline
0.1 & 1 & 1.861 & 38.910 & 370.300 & 411.080  & 0.770 \\ \hline
0.2 & 1 & 1.874 & 25.421 & 353.221 & 380.511 & 0.760 \\ \hline
\end{tabular}%
}\label{tab:processing_time}
\end{table}

The table shows that most of the time is consistently spent on the DDOG stage of the framework. This is due to the particle filter it contains, which must process each particle individually. The DDOG stage also performs the Occupancy Computation, which accounts for the biggest difference between using one and five LiDARs, due to the processing of each individual beam. In the Drivability Computation stage, the time differences between experiments are caused by the resolution change, which is explained by the higher number of cells that must be processed in each drivability computation. The Ground Segmentation stage shows the smallest variation throughout the study, as its computational complexity mainly depends on the number of points from the top LiDAR, which is consistently used. The difference in number of points from the top LiDAR to the other four is of two orders of magnitude. The F1 value increases with the resolution and number of LiDARs which correlates with slightly higher processing times.

Occupancy grid and particle-based approaches are well suited for GPU parallelization, which is commonly exploited to achieve real-time performance~\cite{steyer2018grid,victorgrid}. As explained above, the code in the present study was implemented in a non-optimized, serial configuration. Nevertheless, this implementation allows for the identification of the most computationally demanding tasks and highlights that the components corresponding to the main contributions of this work (GS and DC) exhibit the lowest computational cost.

\subsection{Qualitative Analysis}

In this subsection, a qualitative analysis of the algorithm is presented to provide a better understanding of its behavior in context. The analysis is divided in three: first, all drivability estimations are compared against each other in selected scenes of the Waymo validation dataset to highlight their strengths and weaknesses. Then, the proposed algorithm is compared to our previous work (LOGIC) in order to illustrate the choice of using DST and a DOG. Finally, the algorithm is studied under non-standard conditions such as rainy weather, sloped roads and alternative sensor configurations.

\subsubsection{Drivability Estimation}

In this first part of the qualitative analysis, all drivability estimations are compared to Channel Drivability. This is is done because, together with Intensity, they are the most performing and the only two (with Channel having a slight edge) that could potentially work independently, as shown in the quantitative results of the previous section. 

\begin{figure}[htbp]
\centerline{\includegraphics[width=\linewidth]{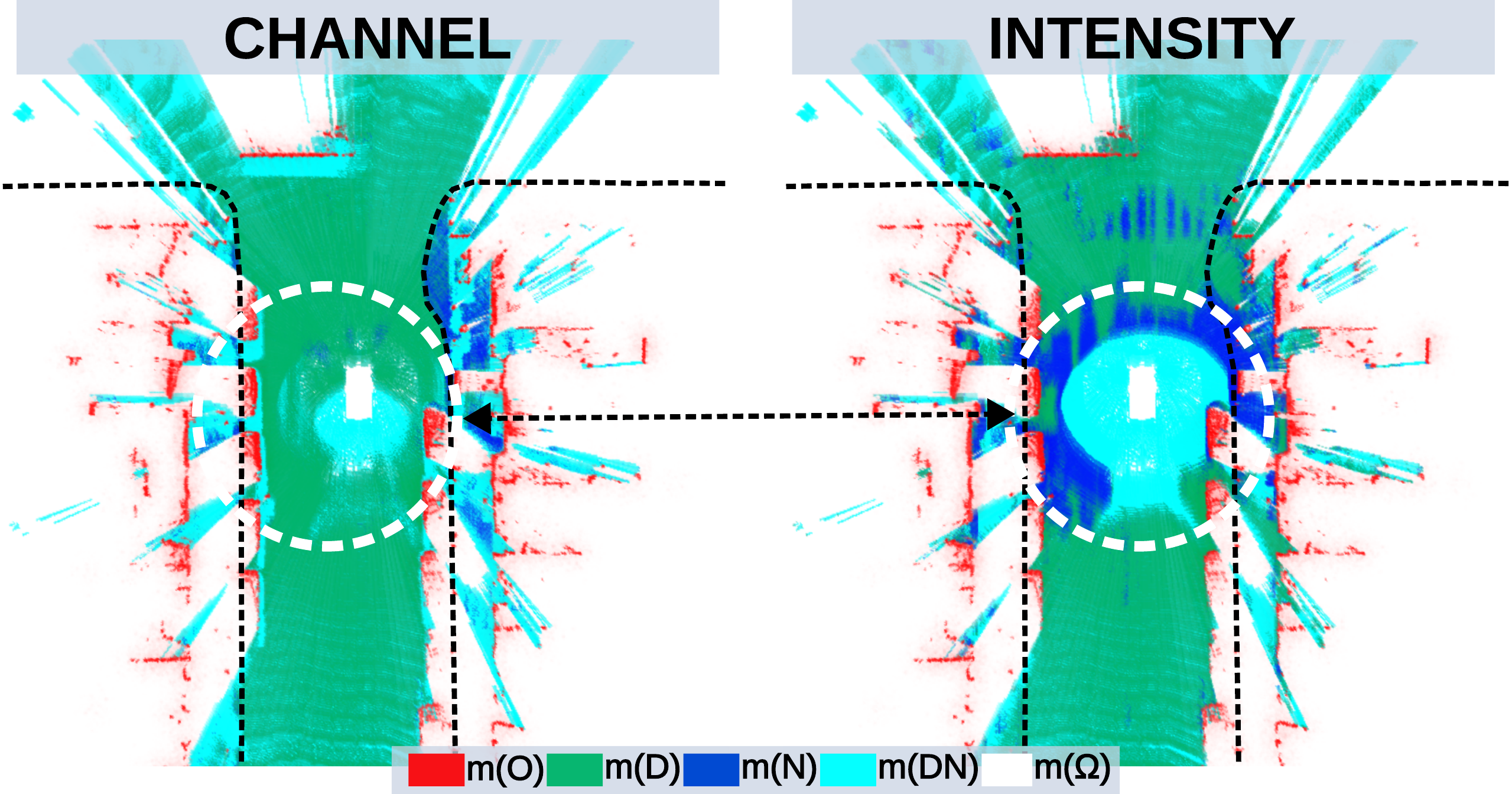}}
\caption{Channel vs Intensity.}
\label{fig:channel_intensity_2}
\end{figure}

Figure~\ref{fig:channel_intensity_2} shows a comparison of Channel versus Intensity, where Channel Drivability is able to correctly detect drivable area where the Intensity Drivability estimation falls short in the area marked by white circles. Black dotted lines show the ground truth map. This happens due to intensity misreadings caused by a wet road that do not affect Channel Drivability, as it relies on geometric features to detect drivable area. 

\begin{figure}[htbp]
\centerline{\includegraphics[width=\linewidth]{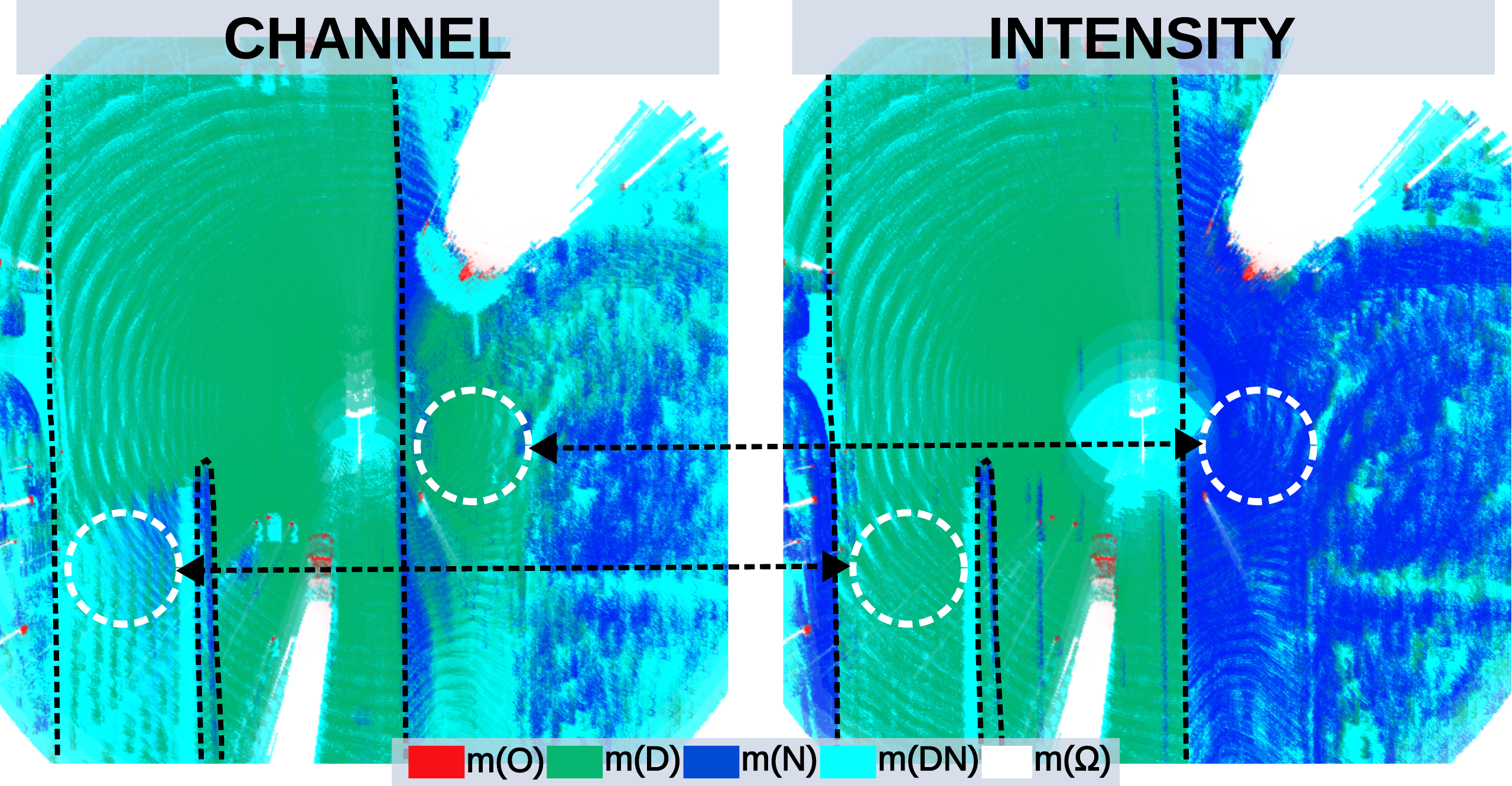}}
\caption{Intensity vs Channel.}
\label{fig:channel_intensity}
\end{figure}

Figure~\ref{fig:channel_intensity} does the same comparison as before, but now Intensity Drivability is able to correctly detect both non-drivable area and drivable area, while Channel Drivability experiments issues, as depicted with the white circles. Intensity Drivability is able to differentiate drivable areas behind traffic medians and sidewalks based on the LiDAR intensity values. On the other hand, the Channel Drivability loses the reference needed to differentiate between sidewalk and road due to the occlusion caused by the median. 

\begin{figure}[htbp]
\centerline{\includegraphics[width=\linewidth]{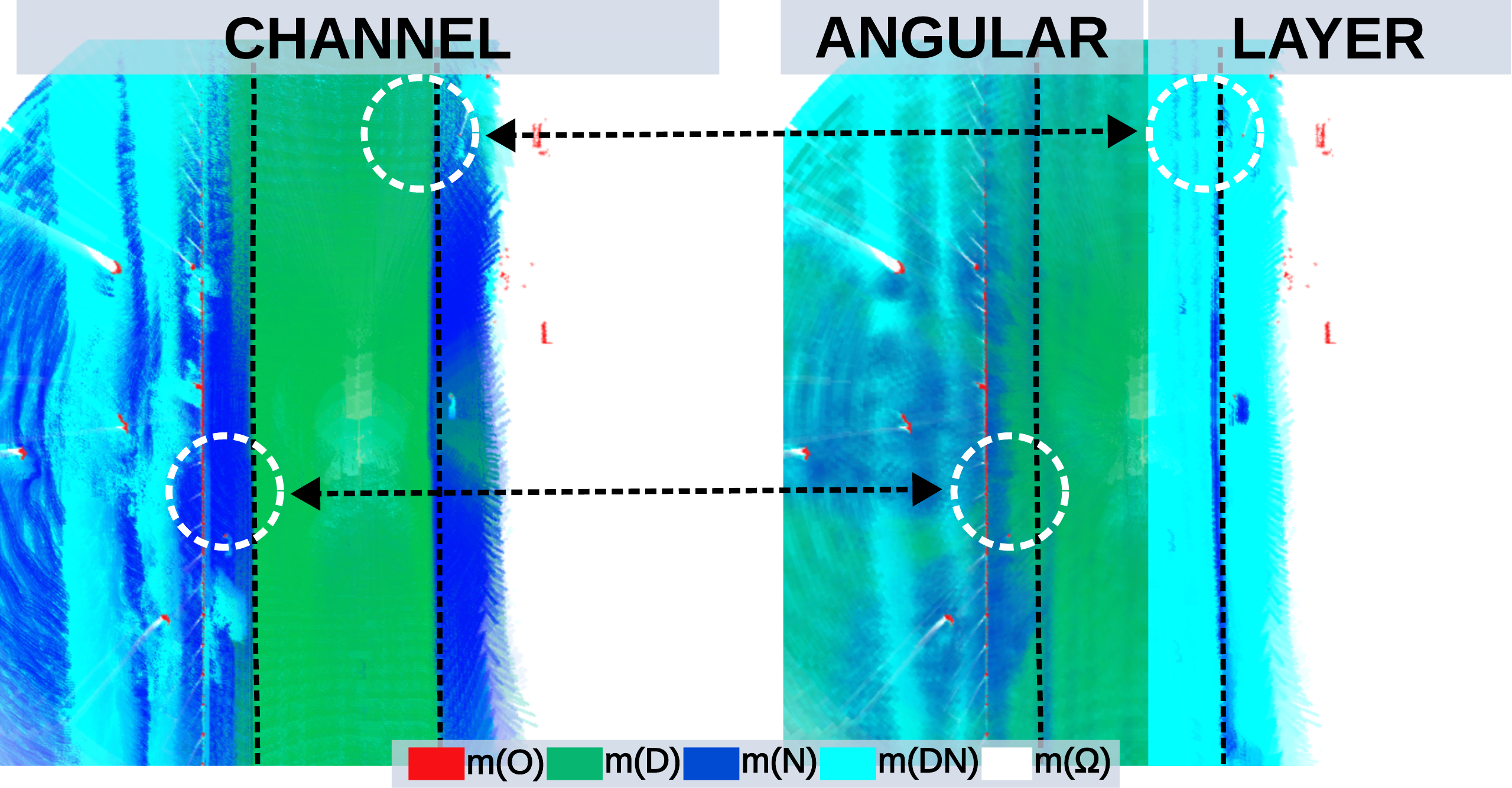}}
\caption{Geometric-based drivabilities compared.}
\label{fig:channel_angular_layer}
\vspace{-10pt}
\end{figure}

Next, drivability estimations based on geometric features (Channel, Angular and Layer) are compared starting in Figure~\ref{fig:channel_angular_layer}. In this figure, all three are compared simultaneously to show how Channel Drivability estimation performs against other two. When comparing Channel vs Angular, it is possible to see that Channel Drivability correctly detects the sidewalk area, while Angular fails due to the local angular differences not being high enough. On the other hand, Layer Drivability only produces non-drivable estimations that detect curbs, while the Channel's higher number of labels are able to estimate drivable and non-drivable area in the road and sidewalk.

\begin{figure}[htbp]
\centerline{\includegraphics[width=\linewidth]{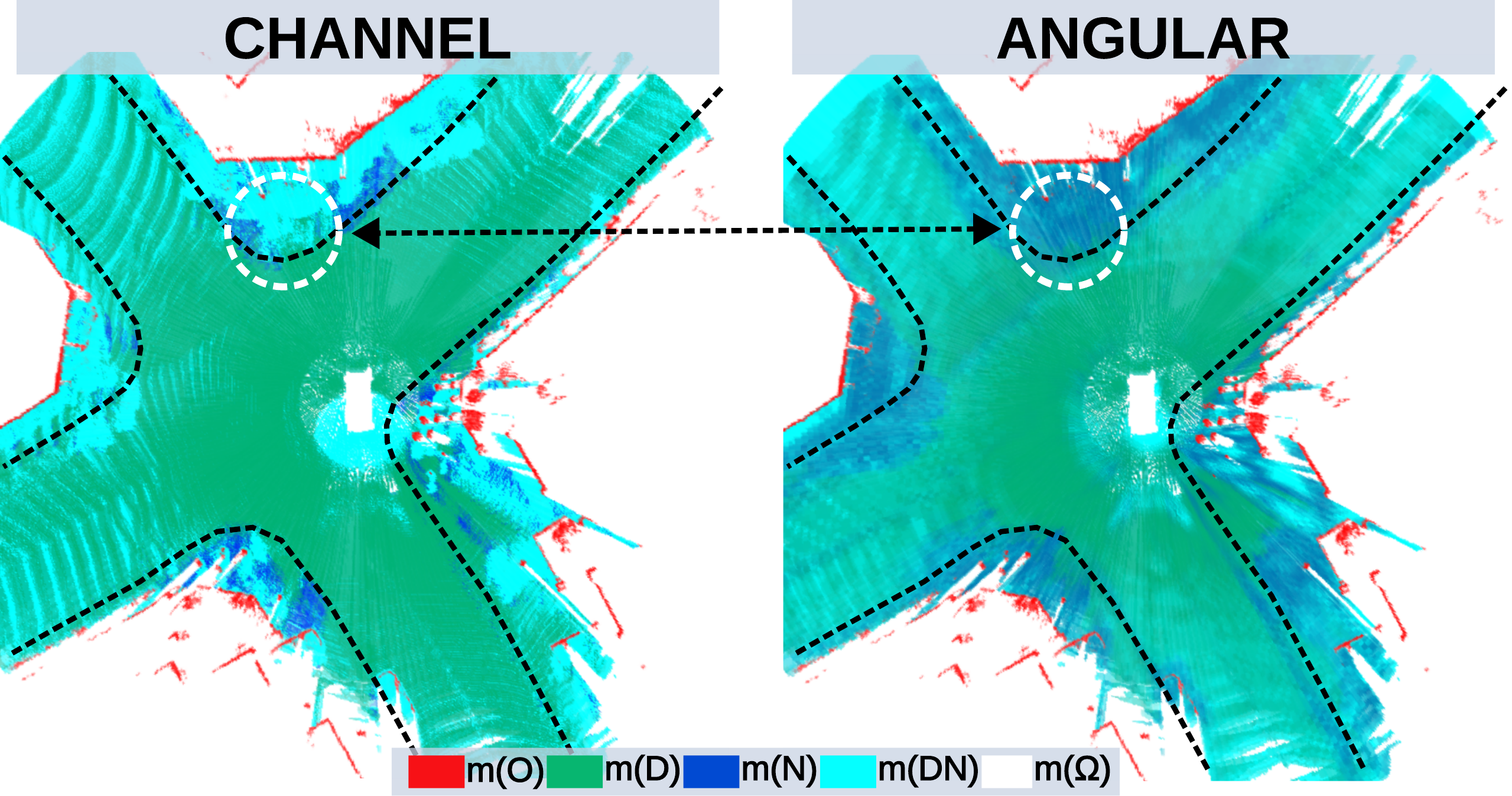}}
\caption{Channel vs Angular.}
\label{fig:channel_angular}
\end{figure}

Angular Drivability estimation, appearing on the right side of Figure~\ref{fig:channel_angular}, is able to detect non-drivable area in cases where Channel understands its free but does not have enough information to mark it as non-drivable. This happens because Angular Drivability estimation performs spatial filtering and fills gaps in the LiDAR information. However, Angular estimation shows lower levels of overall confidence in its estimation due to its dependence on estimated height on unknown areas.

\begin{figure}[htbp]
\centerline{\includegraphics[width=\linewidth]{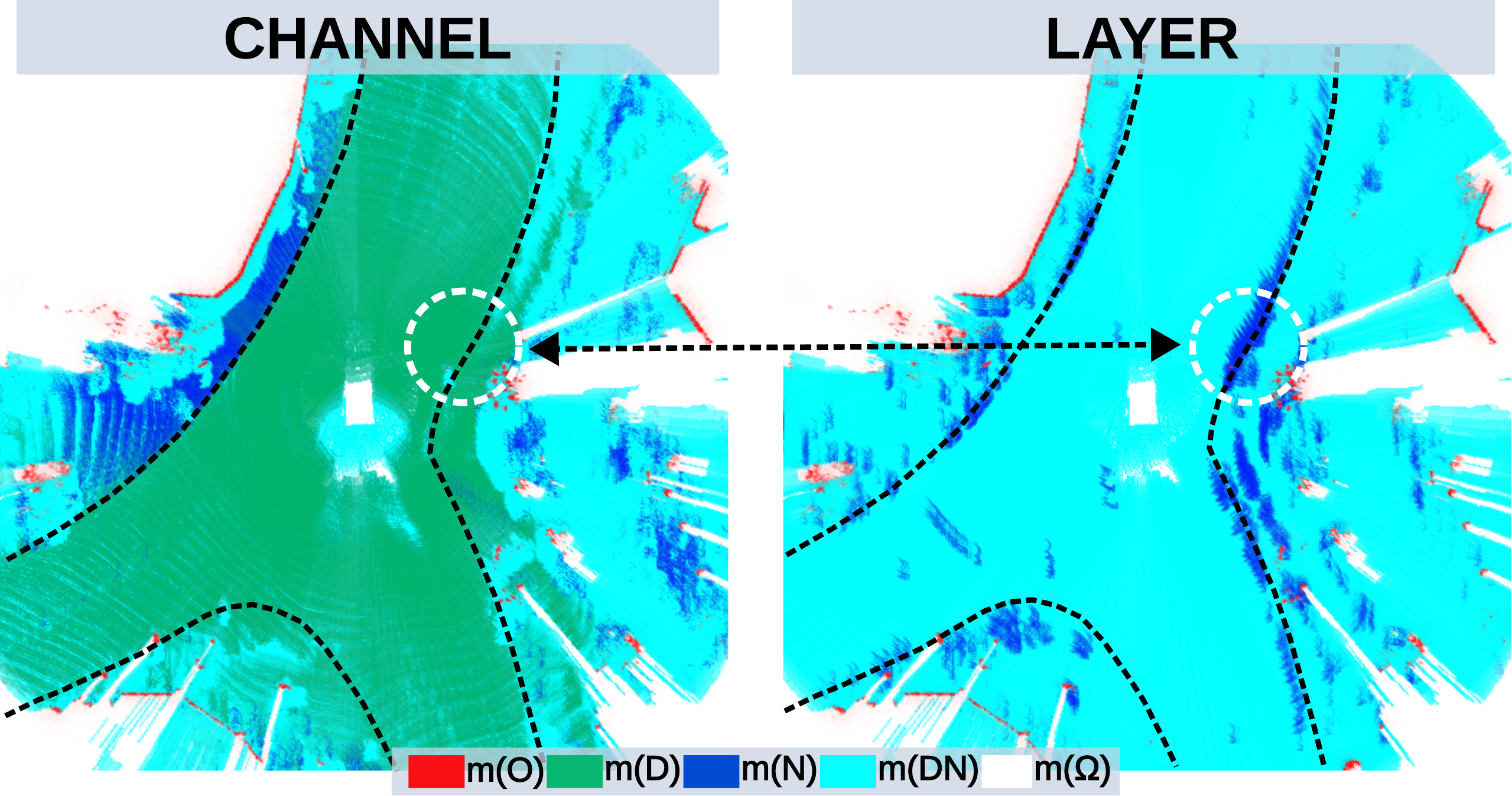}}
\caption{Channel vs Layer. Black dotted lines show the ground truth map.}
\label{fig:channel_layer}
\vspace{-10pt}
\end{figure}

Figure~\ref{fig:channel_layer} compares drivability estimations using Channel versus Layer features. The Layer feature is able to detect non-drivable areas that the Channel features misses, as highlighted with white circles, because it can take advantage of ring patterns.

\subsubsection{Complete Framework}

\begin{figure}[htbp]
\centerline{\includegraphics[width=\linewidth]{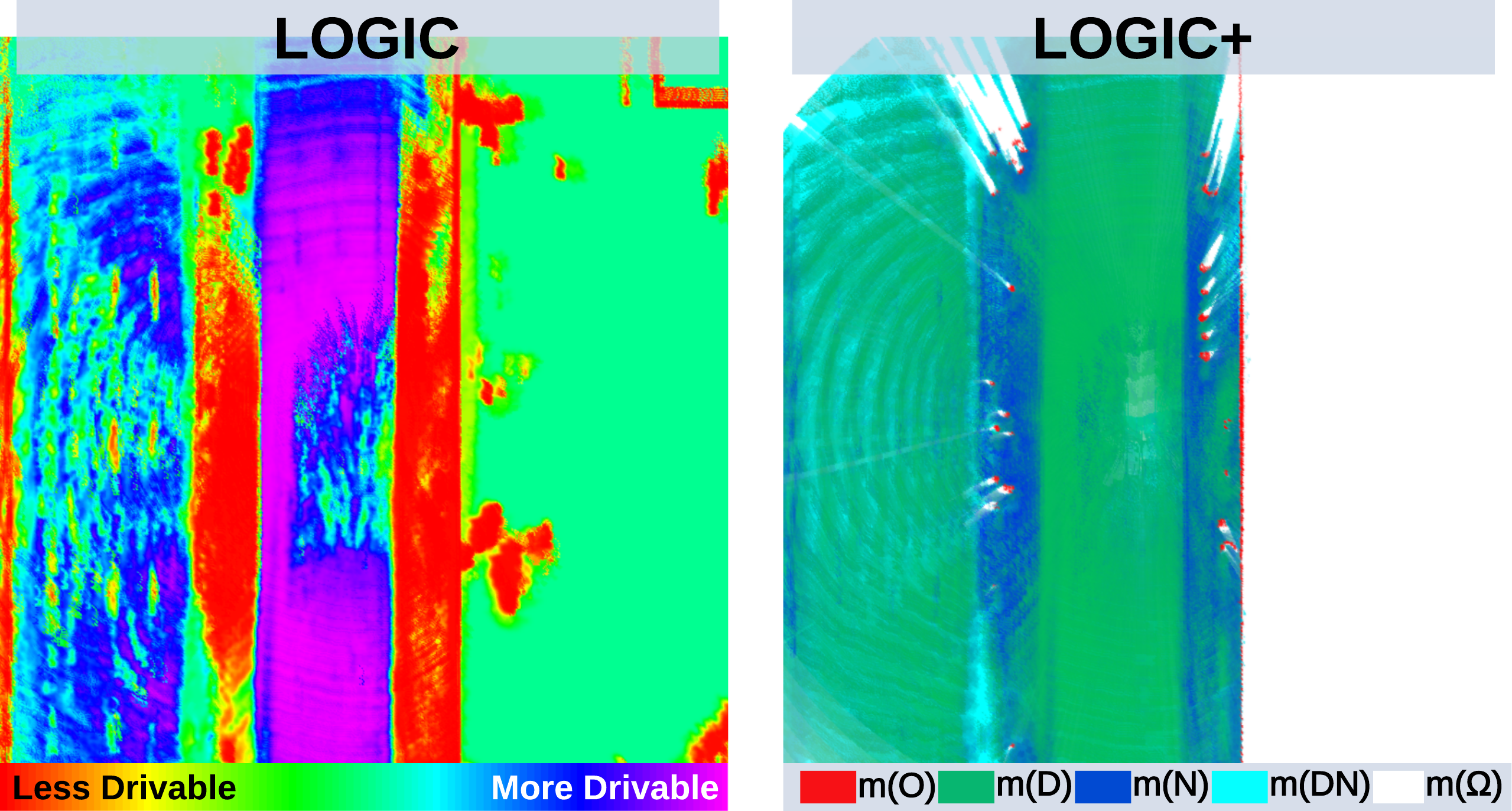}}
\caption{Probability vs Mass.}
\label{fig:prob_vs_mass}
\vspace{-5pt}
\end{figure}

This section of the qualitative analysis shows a comparison of LOGIC versus LOGIC+ that will illustrate the effect of the choices in world modelling and grid representation.
In Figure~\ref{fig:prob_vs_mass}, it is possible to see how representing drivability states with multiple hypotheses instead of a single probability unlocks a deeper understanding of the scene. This is visible when comparing the area to the right of both images; LOGIC shows the complete area in green, denoting a probability of drivability of 0.5, while LOGIC+ marks it in white, which indicates that this area has not been measured yet by any sensor. This difference appears again on the left side, where the distance between LiDAR layers is causing ripples in both algorithms. However, while LOGIC marks it as unknown (also green), LOGIC+ correctly identifies it as free with unknown drivability (cyan).

\begin{figure}[htbp]
\centerline{\includegraphics[width=\linewidth]{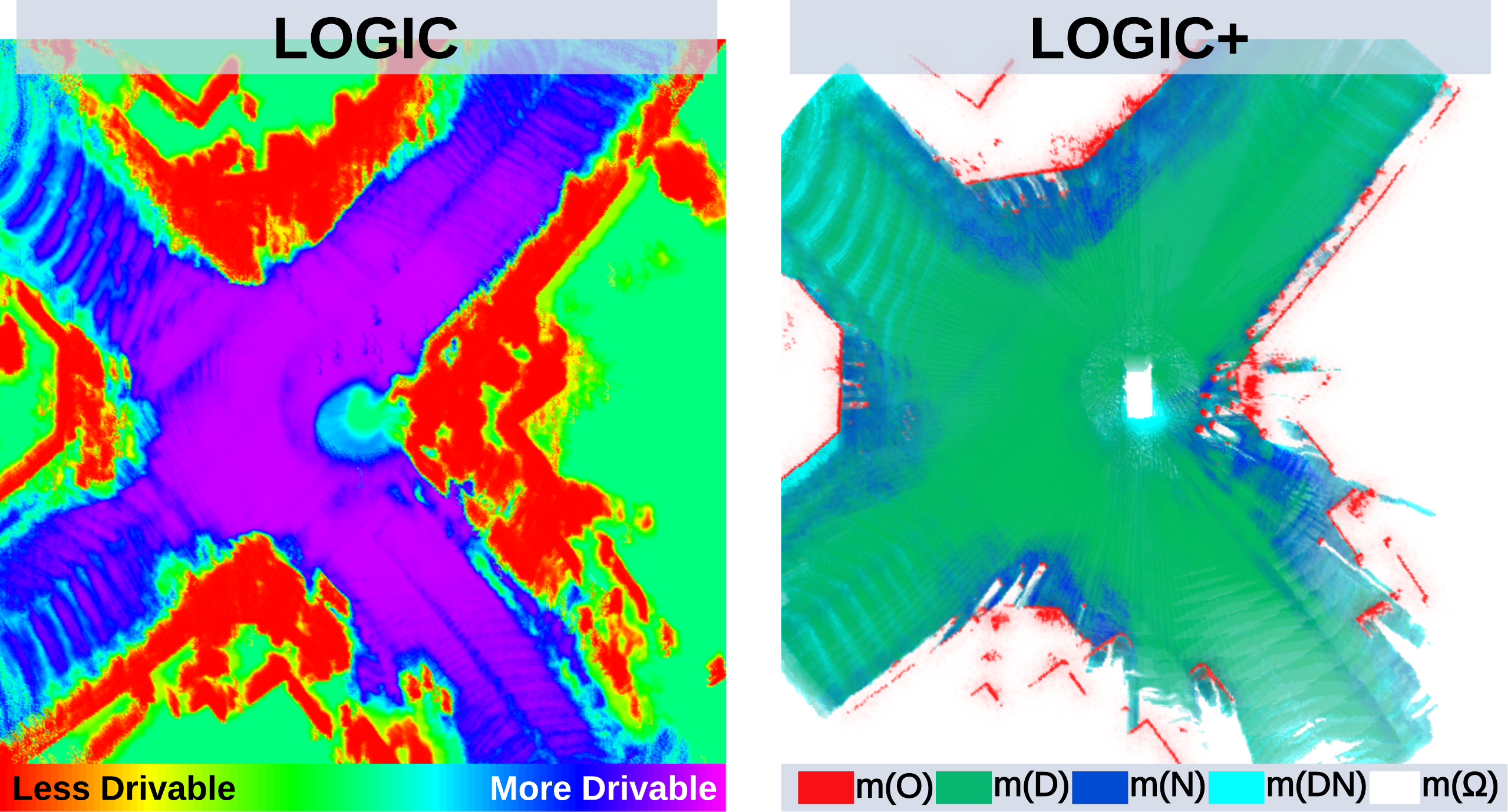}}
\caption{Obstacle detail.}
\label{fig:obstacle_detail}
\end{figure}

Another characteristic of the proposed algorithm is the occupancy computation. The benefit of this can be seen in Figure~\ref{fig:obstacle_detail}, where obstacles are not only specifically represented as individual hypotheses (in red), but also more accurately defined. This allows to better differentiate between obstacles, non-drivable areas and unknown regions, as can be seen in the figure.

\begin{figure}[htbp]
\centerline{\includegraphics[width=\linewidth]{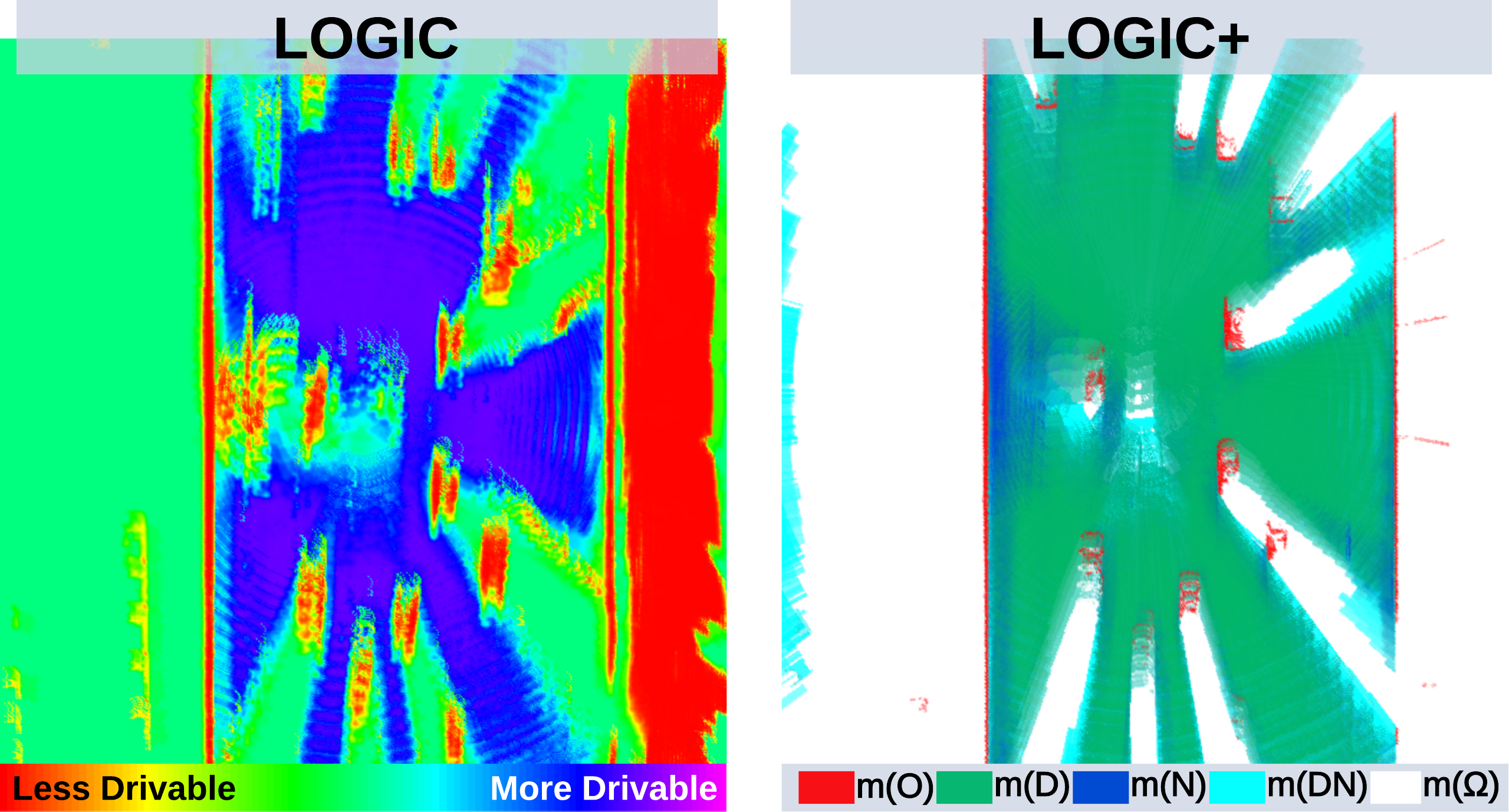}}
\caption{Challenging scenario.}
\label{fig:ton_of_cars}
\vspace{-10pt}
\end{figure}

Figure~\ref{fig:ton_of_cars} shows a challenging scenario with the ego-vehicle surrounded by other vehicles. LOGIC+ marks all cells corresponding to vehicles as occupied and the area behind them, occluded to the sensors, as unknown (white) or free (cyan). The same area is marked by LOGIC with a probability around 0.5, which means that it cannot distinguish between unknown areas or conflicting drivability information.

\begin{figure}[htbp]
\centerline{\includegraphics[width=\linewidth]{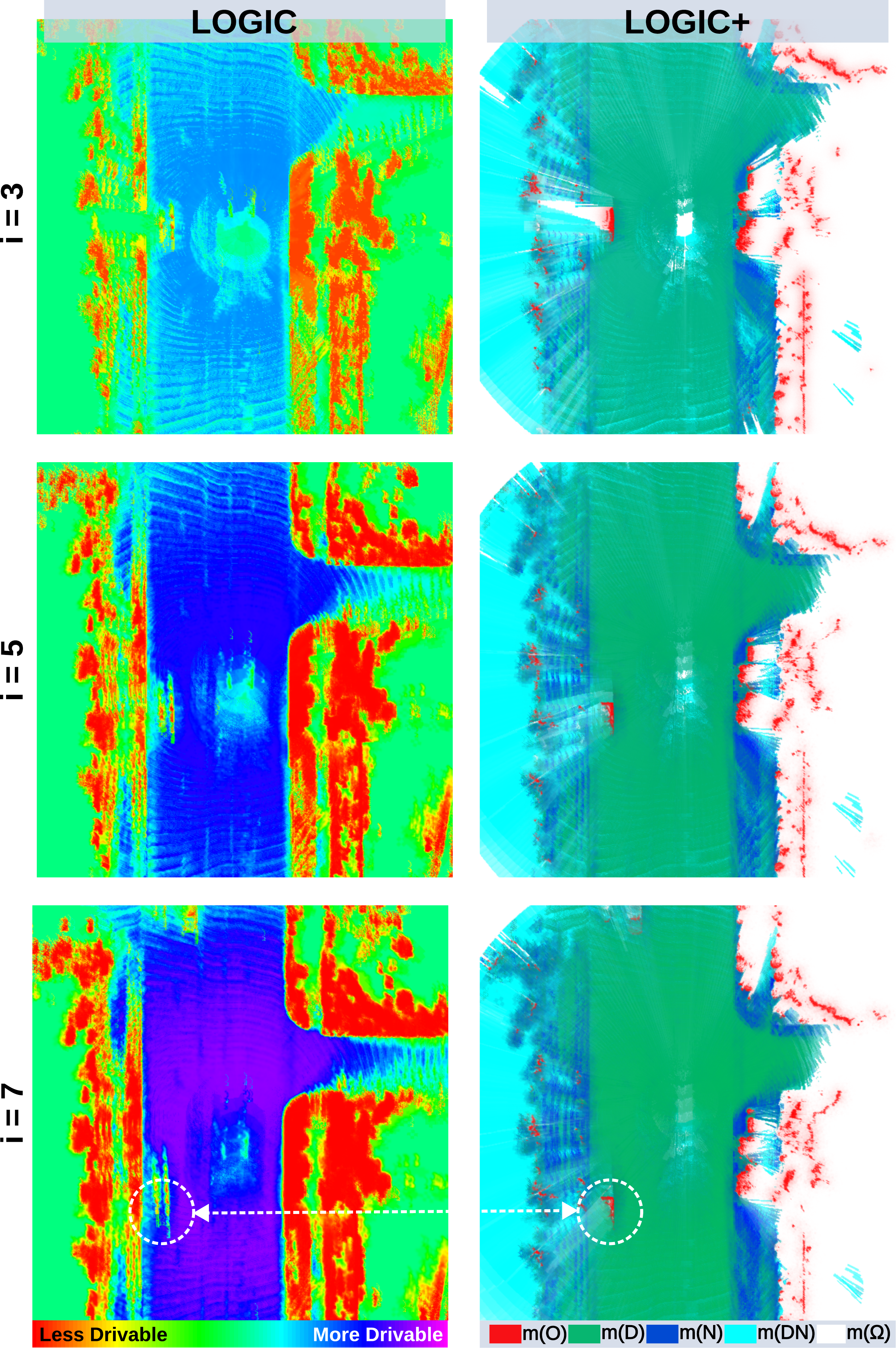}}
\caption{Temporal evolution of the algorithms.}
\label{fig:trails}
\end{figure}

Figure~\ref{fig:trails} shows the temporal evolution of a scenario from the Waymo dataset.

The figure shows how information accumulates over time in the three different frames corresponding to iterations 3, 5 and 7.

Additionally, the left column of Figure~\ref{fig:trails} illustrates how moving vehicles leave trails marked as non-drivable over time. The area marked with a white circle shows how this issue is now tackled by handling of dynamic obstacles in a DDOG.

\subsubsection{Adverse Conditions}

Here, LOGIC+ is studied in non-ideal scenarios, such as adverse weather, sloped roads or lower-grade sensor configurations present in other datasets, in order to better characterize its robustness. The set of parameters was carried over from previous sections and left unchanged for the complete development of the experiments in this section.

\begin{figure}[htbp]
\centerline{\includegraphics[width=\linewidth]{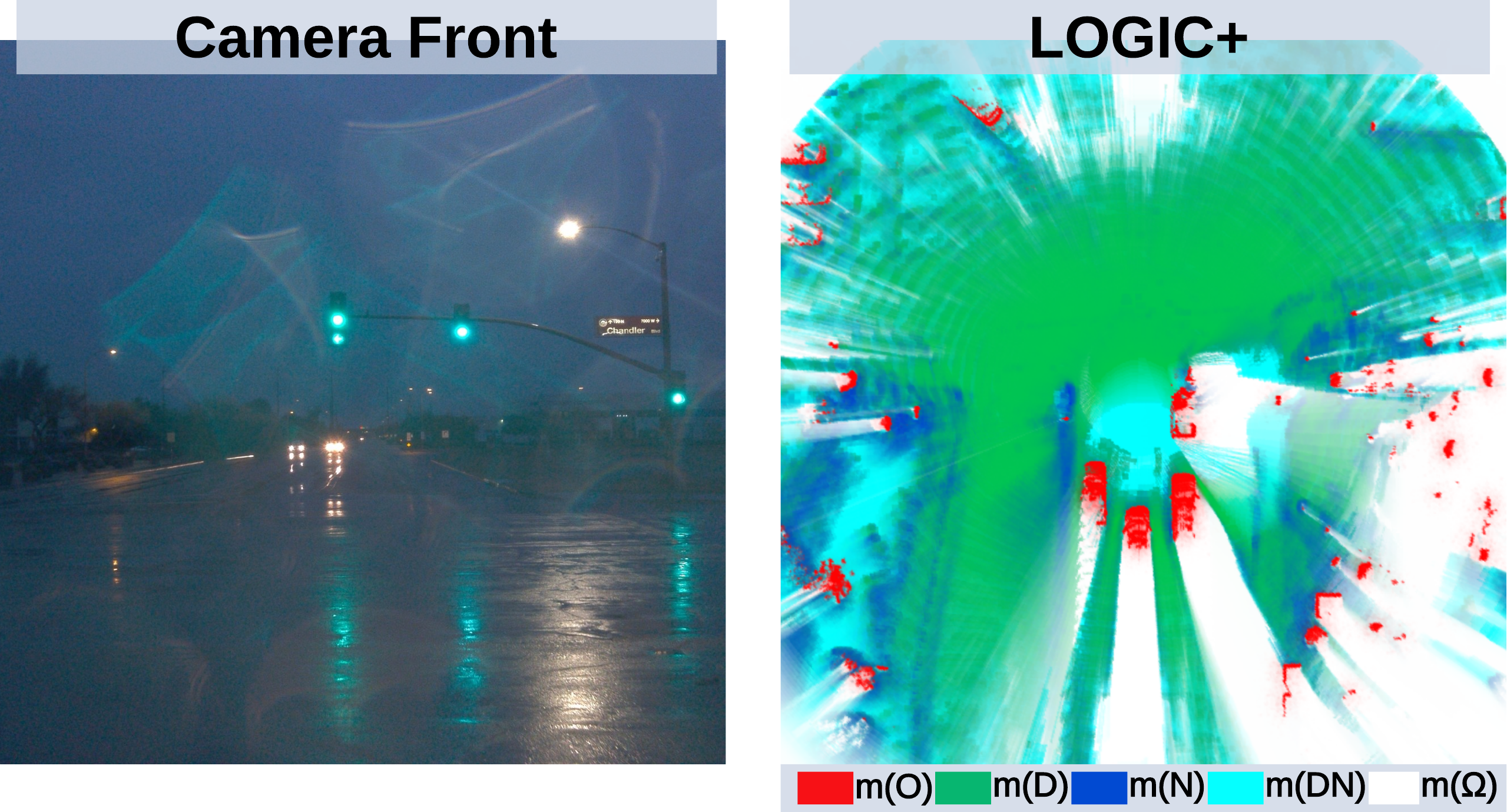}}
\caption{Waymo rain scenario.}
\label{fig:rain}
\end{figure}

Figure~\ref{fig:rain} shows a scene of an intersection from the Waymo dataset under heavy rain conditions. In this context, LOGIC+ can detect drivable and non-drivable areas, along with surrounding obstacles, though its reduced field of view results in a higher percentage of grid cells marked as free or unknown.

\begin{figure}[htbp]
\centerline{\includegraphics[width=\linewidth]{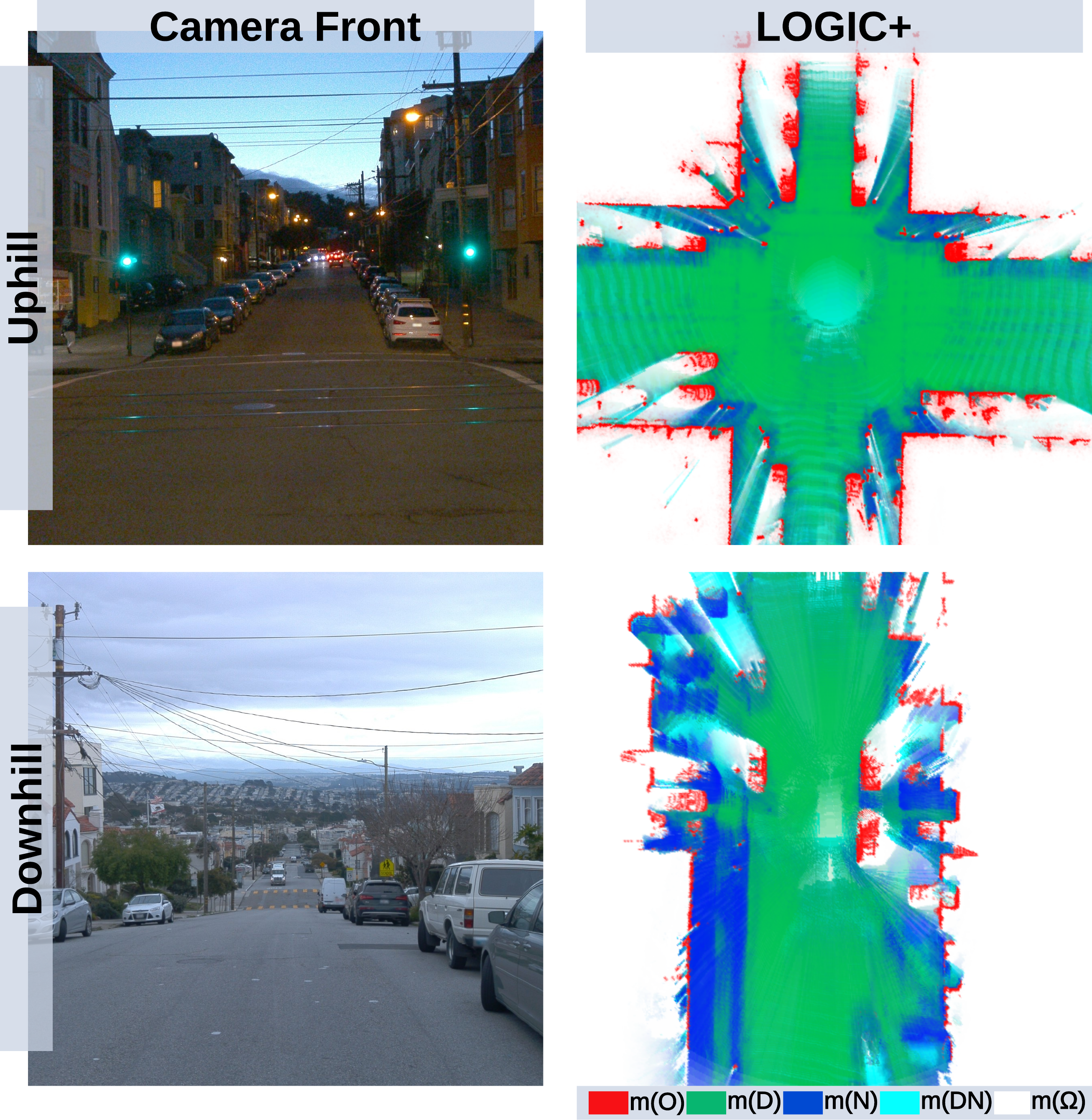}}
\caption{Waymo uphill and downhill road scenarios.}
\label{fig:slope}
\end{figure}

Figure~\ref{fig:slope} shows upwards and downwards slopes present in two of the Waymo validation sequences. This example helps illustrate how LOGIC+ accounts for a situation where the road surface is not flat. The produced grid correctly marks upward and downward slopes as drivable because the rules of the channel-based ground segmentation (see Section~\ref{sec:ground_segmentation}) can handle gradual height differences without classifying them as obstacles.

\begin{figure}[htbp]
\centerline{\includegraphics[width=\linewidth]{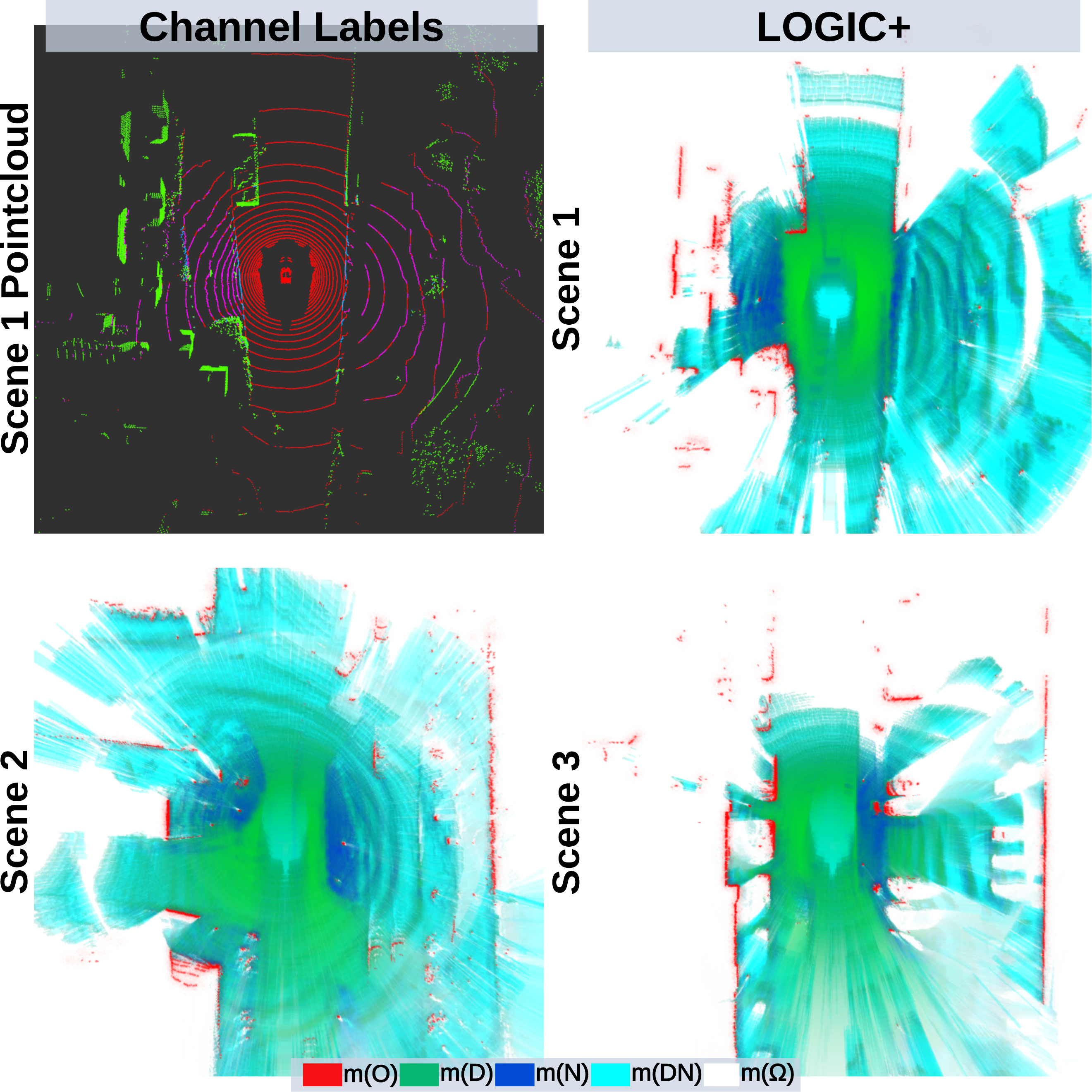}}
\caption{nuScenes study in three different scenarios.}
\label{fig:nuscenes}
\end{figure}

Finally, a study was conducted on an alternative dataset to test the adaptability of LOGIC+ to a different set of sensors. The dataset selected was nuScenes~\cite{nuscenes}, which is a public dataset that provides data collected from urban scenarios in Boston and Singapore using a single 32-Layer LiDAR. Figure~\ref{fig:nuscenes} shows an example of the LiDAR point cloud (labeled using the channel-based segmentation algorithm) and the environment estimation obtained through LOGIC+ for three different scenes, each one addressing a different representative situation. Scene 1, illustrates LOGIC+ behavior on a straight road with sidewalks on both sides. It is possible to see how the reduced LiDAR data density produces more free area as opposed to drivable or non-drivable. This happens because free area is modeled by laser beam travel while drivability is modeled by laser hits. Scene 2 represents an intersection with exits at both sides. Despite the reduced range of the LiDAR sensor, LOGIC+ is able to accumulate enough information over time to appropriately model both side exits. Last, scene 3 depicts a parking zone, setting the focus more on obstacles and illustrating how their location and shapes are also adequately captured.

\section{Conclusion}\label{sec:conclusion}
In this paper, a LiDAR-only method for drivable area detection, which does not rely on training or case-by-case parameter tuning is introduced. This method is coupled with a sensor-agnostic fusion framework that is able to discern between different types of ground. Compared to similar works, the proposed algorithm improves quantitative metrics while providing a deeper understanding of the scene and dealing with moving obstacles. This is accomplished by introducing  confidence computation in feature processing, maximizing the feature detection in LiDAR point clouds, fusing them in a Linear Opinion Pool and making use of the Dempster-Shafer Theory in a Dynamic Drivable Occupancy Grid. The experimental results show that the proposed method is able to deal with a complete validation dataset containing dynamic environments, varying road layouts and high-traffic challenging scenarios. Future works will explore adding drivability estimations using additional sensors, such as RGB cameras or low fidelity maps, producing vectorized drivable area proposals and a real-time implementation that could be tested and deployed in a real vehicle.


\bibliographystyle{IEEEtran}

\bibliography{IEEEabrv,bibliography}

\begin{IEEEbiography}
[{\includegraphics[width=1in,height=1.25in,clip,keepaspectratio]{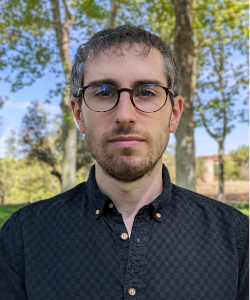}}]{Juan Luis Hortelano } received his master's Degree in Advanced Robotic Systems from the University of Southern Denmark with a specialization in mobile robotics. From 2015 to 2020 he lived and worked in Denmark where he was technical lead in mobile robotics at and developed an antibodies testing robot for the Danish government. Currently, he is a CUDA Researcher and a PhD candidate with research activities related to perception, computer vision and drivable area estimation.
\end{IEEEbiography}
\begin{IEEEbiography}
[{\includegraphics[width=1in,height=1.25in,clip,keepaspectratio]{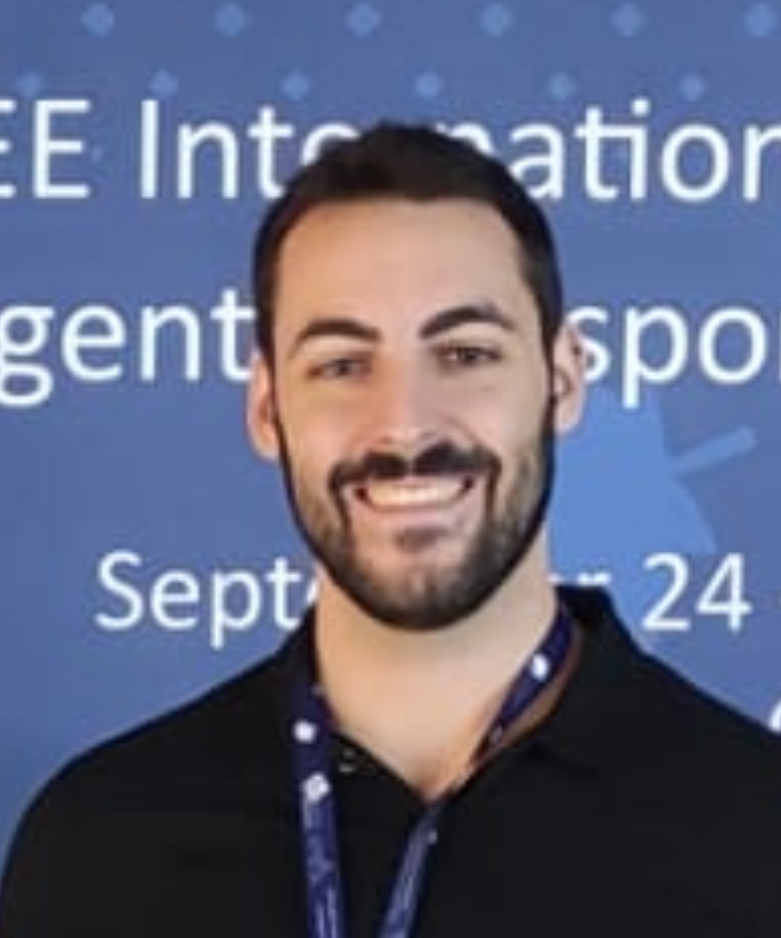}}]{V{\'i}ctor Jim{\'e}nez-Bermejo }
obtained his master's degree in Automation and Robotics in 2019 and his PhD in Automation and Robotics in 2024, both from the Universidad Polit\'{e}cnica de Madrid. His PhD thesis received the ``Cum Laude'' distinction. He is currently a Post-Doctoral Researcher at the Centre for Automation and Robotics (CSIC-UPM) within the AUTOPIA research group in Madrid, Spain. His research interests include autonomous driving, perception, and localization.
\end{IEEEbiography}
\begin{IEEEbiography}
[{\includegraphics[width=1in,height=1.25in,clip,keepaspectratio]{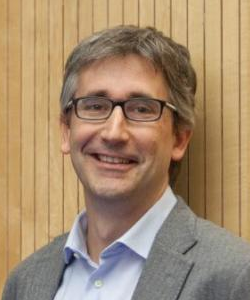}}]{Jorge Villagra } holds a degree in Industrial Engineering from the Polytechnic University of Madrid and a PhD in Real-Time Computing, Robotics and Automatic Control from the École des Mines de Paris (France) since 2006. He leads the AUTOPIA research group at CSIC since October 2016. He has participated in more than 40 R\&D projects of which he is or has been principal investigator in half of them. He is a regular speaker in various specialized forums and has published more than 100 articles in international journals and conferences on decision-making, world modeling, prediction, planning and control of connected and automated vehicles.
\end{IEEEbiography}

\end{document}